\documentclass[]{utexas}

\usepackage[utf8]{inputenc}
\usepackage{url}
\usepackage{amsfonts}
\usepackage{amssymb}
\usepackage{amsmath}
\usepackage{amsthm}
\usepackage{mathtools}
\usepackage{nicefrac}
\usepackage{xspace}
\usepackage{makecell}
\usepackage{array}
\usepackage[normalem]{ulem}
\usepackage{enumitem}
\usepackage{float}
\usepackage{wrapfig}
\usepackage{tabularx}
\usepackage{flafter}
\usepackage{subcaption}

\setcitestyle{numbers,square,comma}

\theoremstyle{plain}
\newtheorem{proposition}{Proposition}

\def\vx{{\bm{x}}}
\def\vz{{\bm{z}}}
\def\vv{{\bm{v}}}
\def\vepsilon{{\bm{\epsilon}}}
\def\vdelta{{\bm{\delta}}}
\def\mI{{\bm{I}}}
\def\mJ{{\bm{J}}}
\newcommand{\E}{\mathbb{E}}
\newcommand{\ourmethod}{JBiFM}

\newcolumntype{Y}{>{\centering\arraybackslash}X}

\newsavebox{\tabfitbox}
\newcommand{\fitlinewidth}[1]{%
  \sbox{\tabfitbox}{#1}%
  \ifdim\wd\tabfitbox>\linewidth
    \resizebox{\linewidth}{!}{\usebox{\tabfitbox}}%
  \else
    \usebox{\tabfitbox}%
  \fi}

\title{There and Back Again: Higher-Order Bidirectional Consistency for Few-Step Flow Matching}

\author[1,*]{Krishna Srikar Durbha}
\author[1,*]{Shashank Gupta}
\author[2]{Alan C. Bovik}

\affiliation[1]{The University of Texas at Austin}
\affiliation[2]{University of Colorado Boulder}

\contribution[*]{Equal contribution}

\date{\today}
\correspondence{\email{krishna.durbha@utexas.edu}, \email{shashank@utexas.edu}}
\metadata[Code and Models]{\href{https://github.com/krishnasrikard/There-and-Back-Again-Higher-Order-Bidirectional-Consistency-for-Few-Step-Flow-Matching}{Link}}

\abstract{
	Principled few-step generation frameworks such as MeanFlow learn the average velocity over a time interval, and Bidirectional Flow Matching (BiFM) extends them to inversion by tying the forward and backward average velocities over the same interval. However, we observe that BiFM, like MeanFlow, is trained only at states constructed from ground-truth data (i.e., teacher forcing), whereas inversion queries the model at states reached by its own steps. We derive zeroth- and higher-order constraints to train the model at these reconstructed states, along with their first-order forms. Through 2D toy experiments, we show that self-forcing degrades generation, whereas anchoring the reconstructed state to ground-truth data improves reconstruction while preserving generation. Hence, we propose \ourmethod{}, which extends BiFM with a single teacher-forced higher-order term that aligns the instantaneous velocity at the reconstructed state with that at the true state. On ImageNet $256{\times}256$, \ourmethod{} improves reconstruction at every model scale and generation at larger scales, achieving a 0.169 (16.9-point) higher SSIM than BiFM at 4 steps on SiT-XL/2. When distilling SD3-Medium, \ourmethod{} reduces FID by 7.52 and 4.48 at 1 and 2 steps, respectively, compared to the next-best student, while best preserving the background in real-image editing.
}

\begin{document}


\newcommand*{\vertbar}{\rule[-0.25ex]{0.5pt}{1.5ex}}
\newcommand*{\horzbar}{\rule[.5ex]{2.5ex}{0.5pt}}
\newcommand{\dd}{\mathrm{d}}
\newcommand{\tkernel}{p}
\newcommand{\action}[2]{\left \langle #1, #2\right \rangle }
\newcommand{\bell}{\mathrm{b}}
\newcommand{\norm}[1]
{\left\Vert#1\right\Vert}
\newcommand{\Norm}[1]{\lvert \! \lvert \! \lvert #1 \rvert \! \rvert \! \rvert}
\newcommand{\abs}[1]{\left\vert#1\right\vert}
\newcommand{\babs}[1]{\Big \vert#1 \Big \vert}
\newcommand{\set}[1]{\left\{#1\right\}}
\newcommand{\parr}[1]{\left (#1\right )}
\newcommand{\brac}[1]{\left [#1\right ]}
\newcommand{\ip}[1]{\left \langle #1 \right \rangle }
\newcommand{\Real}{\mathbb R}
\newcommand{\Nat}{\mathbb N}
\newcommand{\Complex}{\mathbb C}
\newcommand{\eps}{\varepsilon}
\newcommand{\too}{\rightarrow}
\newcommand{\bbar}[1]{\overline{#1}}
\newcommand{\wt}[1]{\widetilde{#1}} 
\newcommand{\wh}[1]{\widehat{#1}} 
\newcommand{\diag}{\textrm{diag}} 
\newcommand{\dist}{d} 
\newcommand{\divv}{\mathrm{div}} 
\newcommand{\vol}{\mathrm{vol}} 
\newcommand{\snr}{\mathrm{snr}}
\newcommand{\logsnr}{\rho}
\newcommand{\trace}{\textrm{tr}} 
\def \bfi{\textbf{\footnotesize{i}}} 
\newcommand{\one}{\mathbf{1}}
\newcommand{\zero}{\mathbf{0}}
\newcommand{\vcc}[1]{\mathrm{vec}(#1)}
\newcommand{\mat}[1]{\bm{[} #1 \bm{]}}
\newcommand{\defe}{\coloneqq}

\def \etal{{et al}.}
\newcommand*{\eg}{{\it e.g.}\@\xspace}
\newcommand*{\ie}{{\it i.e.}\@\xspace}

\maketitle

\section{Introduction}
\label{sec:introduction}

\suppressfloats[t]
\begin{figure*}[t]
    \centering
    \includegraphics[width=\linewidth]{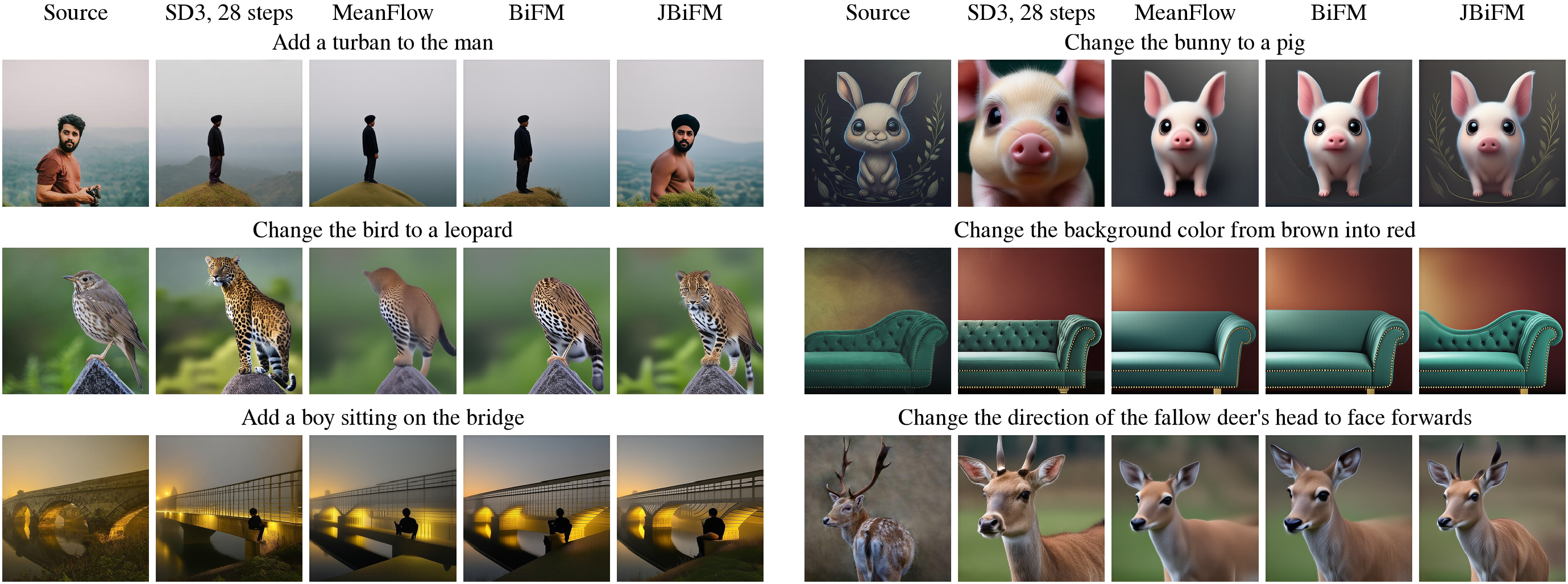}
    \caption{Samples from few-step editing of PIE-Bench images with SD3 students trained by MeanFlow, BiFM, and \ourmethod{} with guidance value of 4 and 8 inference steps, next to SD3-Medium with guidance value of 4 and at 28 steps.}
    \label{fig:teaser}
\end{figure*}

Flow Matching \citep{flow,rectifiedflow,stochasticinterpolants} and diffusion models \citep{ddpm,score-based-generative-modeling} generate high-fidelity images by integrating a learned velocity field from noise to data over many small steps. To bypass this slow iterative sampling without relying purely on teacher distillation \citep{progressive-distillation,alignyourflow}, recent frameworks learn to traverse large time intervals directly either by mapping trajectory points to their origin via consistency models \citep{consistency-models,ict,scm} or by learning flow maps between arbitrary times \citep{flowmapmatching,flowmaps-selfdistillation,shortcut-models,imm}. In particular, MeanFlow \citep{meanflow} parameterizes the average velocity over any time interval, enabling strong one- and few-step generation from scratch.

However, fast generation is only half the battle for downstream tasks like image editing. Unlike paired-data editors \citep{instructpix2pix}, training-free editing relies on \emph{inversion}: mapping a real image back to its corresponding noise latent by running the model's own sampler in reverse \citep{ddim} before regenerating under a new condition while preserving the structure of the source \citep{prompt2prompt,pnpfeatures}. Because standard generative models are trained strictly forward (noise to data), inversion is treated as an afterthought. Compensating for inversion drift typically requires per-step optimization \citep{nulltext}, exactly invertible or higher-order samplers \citep{edict,rfsolver}, per-step trajectory corrections \citep{pnpinversion,rfinversion}, auxiliary inversion networks \citep{swiftedit,icd}, or specialized few-step inversion heuristics \citep{renoise,turboedit}.

Recently, Bidirectional Flow Matching (BiFM) \citep{bifm} exploited a key symmetry of MeanFlow: because the true average velocity over an interval is independent of traversal direction, the same vector moves a noisy state forward to a clean state and a clean state backward to noise. By querying the network from the clean endpoint with a negative time interval and tying this backward average velocity to the forward one, BiFM trains a single network capable of both few-step generation and inversion.

\noindent \textbf{Landing in the right place is not enough.} BiFM, like MeanFlow, is trained with teacher forcing, i.e., the model is only queried at interpolated states built from ground-truth data. During inversion and reconstruction, however, each step queries the model at the state reached by its own previous step, which the model never sees during training. This mismatch between training and sampling is known as exposure bias \cite{ning2023input}, and in the few-step regime each step is large, so even a small miss moves the next query far from the training states. Because BiFM compares forward and backward average velocities only at the given endpoints, it regulates \emph{where} a backward step lands, but not \emph{how the field locally behaves} once it arrives.

\noindent \textbf{Higher-Order Constraints.} To ensure the model both lands in the right place \emph{and} maintains local flow agreement, we introduce a higher-order constraint that enforces instantaneous velocity consistency at the reconstructed state. However, designing this constraint raises a key question: how should the reconstructed state be anchored? Pure self-forcing, i.e., training exclusively on states reached by the model's own rollouts, mitigates exposure bias \cite{ning2023input, scheduledsampling} but unanchors the trajectory from the data manifold. As our toy experiments confirm, such purely self-consistent variants degrade generation quality. Our method, \ourmethod{}, strikes a balance between these two extremes. Specifically, we take a backward step starting from a less noisy state, evaluate the predicted velocity field at the resulting state, and supervise it against the model's instantaneous velocity prediction at the corresponding true state. Our contributions are summarized as follows:
\begin{itemize}
    \item We observe that bidirectional average-velocity models are trained with teacher forcing while inversion queries them at states reached by their own steps. We introduce higher-order consistency constraints that train the model at these reconstructed states, ranging from teacher forcing to self forcing, together with their first-order forms.
    \item Through systematic analysis on toy targets, we show that self-forced variants degrade generation, whereas anchoring the reconstructed state against ground-truth data improves reconstruction and preserves generation.
    \item We propose \ourmethod{} (Joint BiFM), which adds a single teacher-forced higher-order term to BiFM and reduces to BiFM without it. On class-conditional ImageNet $256{\times}256$ from SiT-B/2 to SiT-XL/2, \ourmethod{} improves reconstruction over BiFM at every size and generation at SiT-L/2 and SiT-XL/2.
    \item We distill SD3-Medium into few-step students, where \ourmethod{} lowers FID at 1 and 2 steps by 7.52 and 4.48 over the next-best student and achieves the best LPIPS and PSNR at every step count when editing via RF-Inversion.
\end{itemize}
\section{Preliminaries}
\label{sec:preliminaries}

\begin{figure*}[t]
	\centering
	\includegraphics[width=\linewidth]{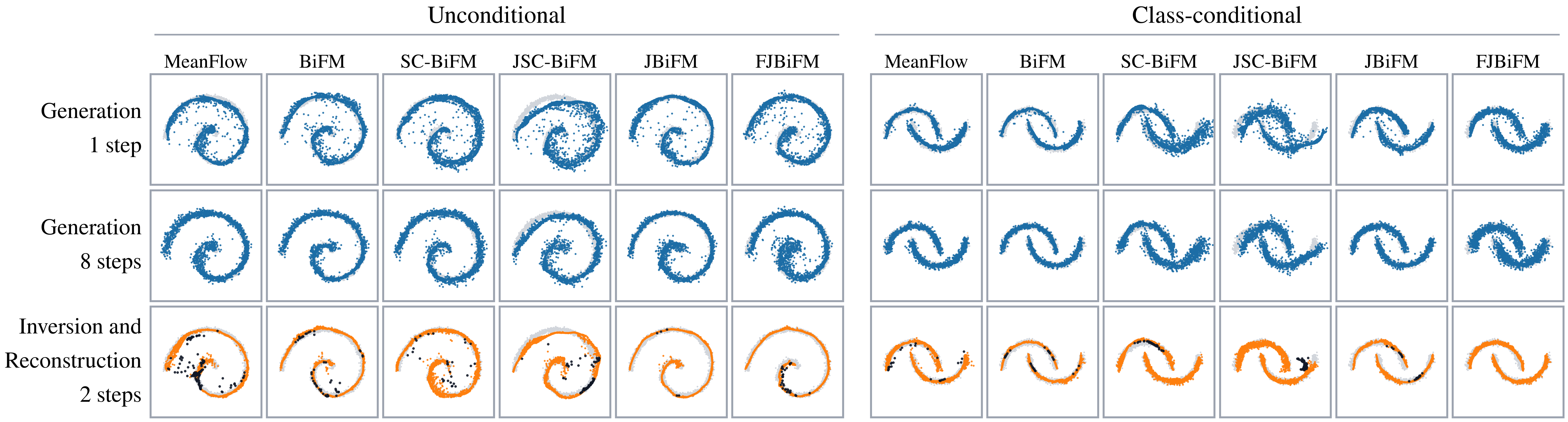}
	\caption{Generation and inversion on unconditional and class-conditional toy targets. Grey points show the data, generation is shown in blue, and reconstruction after inversion in orange. Black points mark reconstructions that land farther from their starting points than a tenth of the data's extent. We show 2,000 points.}
	\label{fig:toy_frameworks}
\end{figure*}

\paragraph{Path and instantaneous velocity.} We use the linear interpolation path \cite{flow,sit}. For $\vx \sim p_{\text{data}}$, $\vepsilon \sim \mathcal{N}(\mathbf{0}, \mI)$, and $t \in [0, 1]$,
\begin{align}
    \vz_{t} \;=\; \alpha_{t} \vx + \sigma_t \vepsilon,
    \qquad \alpha_t = 1 - t,\;\; \sigma_t = t,
    \label{eq:interpolant}
\end{align}
so $t = 0$ is data and $t = 1$ is noise. The instantaneous velocity along this path is constant in $t$:
\begin{align}
    \vv^\star \;=\; \dot{\alpha}_t \vx + \dot{\sigma}_t \vepsilon
    \;=\; \vepsilon - \vx.
    \label{eq:v_star}
\end{align}
We reserve $t$ and $r$ for two sampled times with $t \geq r$ and write $\vz_t, \vz_r$ for the corresponding interpolated states, both built from the \emph{same} realization of $(\vx, \vepsilon)$:
\begin{align}
    \vz_t = \alpha_t \vx + \sigma_t \vepsilon,
    \qquad
    \vz_r = \alpha_r \vx + \sigma_r \vepsilon.
    \label{eq:zt_zr}
\end{align}
We call $h = t - r \geq 0$ the interval. On the linear path, $\vz_t - \vz_r = h\, \vv^\star$, i.e., the two analytically-defined endpoints are exactly $h$ apart along the constant velocity $\vv^\star$.

\paragraph{Average velocity and the MeanFlow identity.} MeanFlow \cite{meanflow} parameterizes the \emph{average} velocity over an interval rather than the instantaneous one. The network $u_\theta(\vz_{t}, t, h)$ takes a current time $t$ and a signed interval $h$ and predicts
\begin{align}
    u(\vz_t, t, h) \;\triangleq\; \frac{1}{h} \int_r^t v(\vz_\tau, \tau)\,
    \mathrm{d}\tau, \qquad h = t - r,
    \label{eq:avg_velocity}
\end{align}
where $v(\vz_\tau, \tau)$ is the marginal instantaneous field. This makes a finite step along the marginal flow exact by construction, $\vz_r = \vz_t - h\, u(\vz_t, t, h)$. Two interpolants built from the same $(\vx, \vepsilon)$ generally do not lie on one such trajectory, and we refer to this gap as the drift. Differentiating \eqref{eq:avg_velocity} in $t$ gives the MeanFlow identity
\begin{align}
    u(\vz_t, t, h) \;=\; v(\vz_t, t) \;-\; h\, \frac{\mathrm{d}}{\mathrm{d}t}
    u(\vz_t, t, h).
    \label{eq:mf_identity}
\end{align}
Turning \eqref{eq:mf_identity} into a regression target and using the sample-conditional velocity $\vv^\star$ in place of the marginal $v(\vz_t, t)$ gives the MeanFlow objective,
\begin{align}
\begin{aligned}
\mathcal{L}_{\text{MF}}(\theta)
    &= \E \big\| u_\theta(\vz_t, t, h)
        - \mathrm{sg}(u_{\text{tgt}}) \big\|^2, \\
u_{\text{tgt}}
    &= \vv^\star - h \big( \vv^\star \partial_{\vz} u_\theta
        + \partial_t u_\theta \big),
\end{aligned}
\label{eq:mf_loss}
\end{align}
where the bracketed term is a Jacobian-vector product computed with forward-mode autodiff, $\partial_t$ differentiates through both the time input and the interval $h = t - r$ at fixed $r$, and $\mathrm{sg}(\cdot)$ is stop-gradient. When $r = t$, $h = 0$ and $u_{\text{tgt}} = \vv^\star$, so \eqref{eq:mf_loss} reduces to ordinary flow matching.

\paragraph{Bidirectional Flow Matching.} BiFM \cite{bifm} adds a consistency term to \eqref{eq:mf_loss} that queries the network from both ends of an interval. The \emph{forward} query starts at the noisy endpoint and integrates toward the clean one, $u_{\text{fwd}} \triangleq u_\theta(\vz_t, t, h)$ with $h \geq 0$. The \emph{backward} query starts at the clean endpoint and integrates toward the noisy one, over the same interval but from the other end, so it takes the \emph{negative} interval, $u_{\text{bwd}} \triangleq u_\theta(\vz_r, r, -h)$. The \emph{diagonal} or instantaneous query uses a zero interval, $v_\theta(\vz, \tau) \triangleq u_\theta(\vz, \tau, 0)$. Because \eqref{eq:mf_loss} only ever samples $h = t - r \geq 0$, the negative-interval backward query is never directly supervised by $\mathcal{L}_{\text{MF}}$. It is supervised only by the consistency terms introduced below:
\begin{align}
    \mathcal{L}_{\text{BiFM}}(\theta) = \mathbf{1}_{(t \ne r)} \cdot
    D\big( \mathrm{sg}(u_{\text{fwd}}) - u_{\text{bwd}} \big),
    \label{eq:bifm}
\end{align}
where $u_{\text{fwd}}$ is detached and reused from the forward pass already computed for $\mathcal{L}_{\text{MF}}$, $D(\vdelta)$ is the per-coordinate Pseudo-Huber distance defined in Appendix~\ref{app:robust}, and the indicator excludes $h=0$. The full BiFM objective is $\mathcal{L}_{\text{MF}} + w_{\text{b}}\, \lambda(k)\, \mathcal{L}_{\text{BiFM}}$ with a linear warm-up $\lambda(k)$ over training steps $k$. We provide related work in Section~\ref{sec:related}.
\section{Method}
\label{sec:method}

\begin{figure*}[tb]
	\centering
	\includegraphics[width=\linewidth]{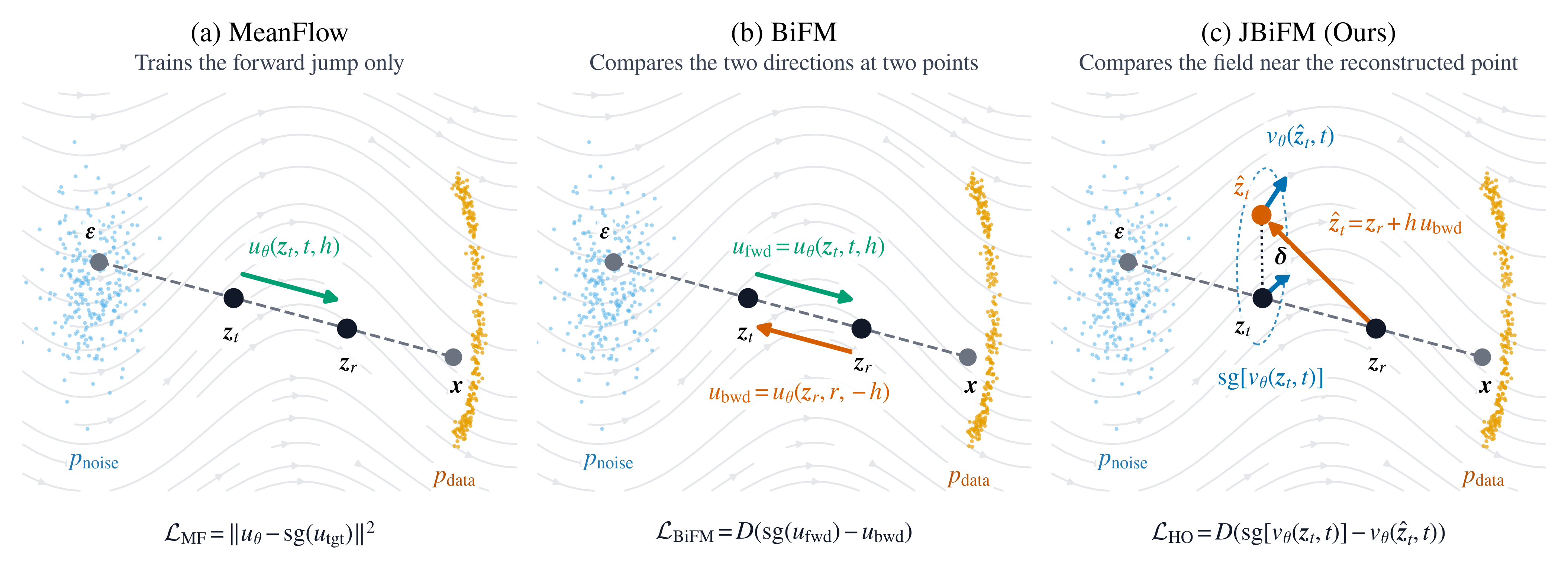}
	\caption{Overview of the proposed method. Arrows show the steps $-h\,u_{\text{fwd}}$ and $+h\,u_{\text{bwd}}$.}
	\label{fig:method}
\end{figure*}

Bidirectional consistency in \eqref{eq:bifm} aligns forward and backward average velocities only at the ground-truth endpoints $\vz_t$ and $\vz_r$, leaving the velocity field unconstrained at nearby off-path states. During inversion, however, each imperfect step lands slightly off the true trajectory, querying the network in a regime never seen during training. To regularize the field off the path, \ourmethod{} takes a backward step from $\vz_r$ to a reconstructed state $\hat{\vz}_t$ and matches the instantaneous velocities at $\hat{\vz}_t$ and $\vz_t$ (Section~\ref{sec:reconstructed}). We then show why anchoring this backward step at the clean endpoint via teacher forcing avoids the degenerate collapse of self-forced round trips (Section~\ref{sec:anchor}), and validate the resulting family of objectives on 2D toy targets before detailing our training procedure (Section~\ref{sec:toy}). Figure~\ref{fig:method} illustrates our framework.

\subsection{Higher-Order Consistency at Reconstructed States}
\label{sec:reconstructed}

To expose the model to off-path states during training, we take a backward step from the clean endpoint $\vz_r$ using $u_{\text{bwd}} = u_\theta(\vz_r, r, -h)$ from \eqref{eq:bifm}:
\begin{align}
    \hat{\vz}_t \;\triangleq\; \vz_r \;+\; h\, u_{\text{bwd}}.
    \label{eq:reconstruction}
\end{align}
Along the linear path $\vz_t = \vz_r + h\, \vv^\star$, this reconstructed state misses the true endpoint by a single-step error:
\begin{align}
    \hat{\vz}_t \;-\; \vz_t \;=\; h\, \big( u_{\text{bwd}} - \vv^\star \big).
    \label{eq:identity}
\end{align}
Thus, $\hat{\vz}_t$ naturally probes the off-path neighborhood visited during inversion without running an expensive multi-step rollout.

Controlling only where a step lands is a \emph{zeroth-order} constraint on position, which does not prevent the velocity field from curving away near $\hat{\vz}_t$. To keep trajectories stable across multiple steps, the local flow direction at $\hat{\vz}_t$ should agree with that at $\vz_t$. Using the instantaneous velocity $v_\theta(\vz, \tau) = u_\theta(\vz, \tau, 0)$, we introduce a \emph{higher-order} (HO) consistency loss:
\begin{align}
    \mathcal{L}_{\text{HO}}(\theta) = \mathbf{1}_{(t \ne r)} \cdot
    D\big( \mathrm{sg}[v_\theta(\vz_t, t)] - v_\theta(\hat{\vz}_t, t) \big),
    \label{eq:ho}
\end{align}
where $D(\vdelta)$ is the Pseudo-Huber distance and $\mathrm{sg}[\cdot]$ detaches the target branch.

This objective regularizes the model through two complementary gradient pathways. First, gradients flowing through $\hat{\vz}_t$ update $u_{\text{bwd}}$ so that backward steps land in regions whose local flow matches the target state. Second, gradients flowing directly through $v_\theta(\hat{\vz}_t, t)$ smooth the instantaneous velocity field in the neighborhood of $\vz_t$. To leading order, \eqref{eq:ho} acts as a Jacobian-weighted regression pulling $u_{\text{bwd}}$ toward $\vv^\star$ while suppressing sensitivity to step errors along $\mJ_v(\vz_t)$, which prevents small inversion errors from compounding across steps.

\begin{proposition}[First-order form for the teacher-forced HO term]
\label{prop:ho_teacher}
Let $v_\theta(\cdot, t)$ be three times continuously differentiable, let $t \ne r$, and let $\vdelta = \hat{\vz}_t - \vz_t = h\,(u_{\text{bwd}} - \vv^\star)$ as in \eqref{eq:identity}. Then
\begin{align}
\begin{aligned}
&v_\theta(\hat{\vz}_t, t) - v_\theta(\vz_t, t) \\
&\quad = \mJ_v(\vz_t)\, \vdelta
    + \mathcal{O}(\|\vdelta\|^2), \\
&\text{where } \mJ_v(\vz_t) \triangleq \partial_{\vz}\, u_\theta(\vz, t, 0)
    \big|_{\vz = \vz_t},
\end{aligned}
\label{eq:taylor}
\end{align}
and, for the squared distance,
\begin{align}
\begin{aligned}
    \mathcal{L}_{\text{HO}} \;&=\; \tfrac{h^2}{d}\,
    \big\| \mJ_v(\vz_t)\, \big(u_{\text{bwd}} - \vv^\star\big) \big\|^2 \\
    &\quad + \mathcal{O}\big(h^3\, \|u_{\text{bwd}} - \vv^\star\|^3\big).
\end{aligned}
\label{eq:ho_linearised}
\end{align}
\end{proposition}

\subsection{Teacher Forcing vs. Self Forcing}
\label{sec:anchor}

A natural alternative is to start the backward step from the model's own forward landing $\hat{\vz}_r = \vz_t - h\, u_{\text{fwd}}$ rather than the clean endpoint $\vz_r$. Stepping back gives a self-forced round trip $\hat{\vz}_t = \hat{\vz}_r + h\, \hat{u}_{\text{bwd}}$ with $\hat{u}_{\text{bwd}} = u_\theta(\hat{\vz}_r, r, -h)$. Training this round trip to close in latent space (SC-BiFM) enforces \emph{zeroth-order self forcing}, which is equivalent to matching forward and backward directions.

\begin{proposition}[Round-trip closure is direction agreement]
\label{prop:roundtrip}
For the self-forced round trip,
\begin{align}
    \hat{\vz}_t - \vz_t \;=\; h\, \big( \hat{u}_{\text{bwd}} - u_{\text{fwd}} \big),
    \label{eq:roundtrip}
\end{align}
so for $t \ne r$, $\hat{\vz}_t = \vz_t$ if and only if $\hat{u}_{\text{bwd}} = u_{\text{fwd}}$.
\end{proposition}

Applying the higher-order loss \eqref{eq:ho} to this self-forced round trip yields a self-consistent HO objective that weights the direction disagreement of Proposition~\ref{prop:roundtrip} by the local Jacobian.

\begin{proposition}[First-order form of the self-consistent HO term]
\label{prop:ho_self}
Under the assumptions of Proposition~\ref{prop:ho_teacher}, with $\hat{\vz}_t = \hat{\vz}_r + h\, \hat{u}_{\text{bwd}}$ from the self-forced round trip and the squared norm,
\begin{align}
\begin{aligned}
    \mathcal{L}_{\text{HO-SC}} \;&=\; \tfrac{h^2}{d}\,
    \big\| \mJ_v(\vz_t)\, \big(\hat{u}_{\text{bwd}} - u_{\text{fwd}}\big) \big\|^2 \\
    &\quad + \mathcal{O}\big(h^3\, \|\hat{u}_{\text{bwd}} - u_{\text{fwd}}\|^3\big).
\end{aligned}
\label{eq:hosc_linearised}
\end{align}
\end{proposition}

In principle, self forcing closes the gap between training and inference by exercising both halves of the trajectory traversed during inversion, and $\mathcal{L}_{\text{HO-SC}}$ vanishes identically at the exact flow map. In practice, however, self forcing introduces an optimization pathology: in JSC-BiFM, both $\hat{u}_{\text{bwd}}$ and $u_{\text{fwd}}$ are learned outputs, allowing their disagreement and insensitive directions of $\mJ_v$ to shrink jointly along a degenerate escape route. Empirically, this degrades generation quality in our 2D toy experiments (Section~\ref{sec:toy}).

To prevent this collapse, \ourmethod{} keeps the teacher-forced backward lookback \eqref{eq:reconstruction}. Due to discretization drift, $\mathcal{L}_{\text{HO}}$ does not vanish identically at the exact flow map, trading a small bias for a fixed anchor to data: the target $\vv^\star$ is pinned by the ground-truth trajectory, the reconstruction bootstraps a single step from $\vz_r$, and the model is never queried at $\hat{\vz}_r$.

\subsection{From the Constraint Ladder to \ourmethod{}}
\label{sec:toy}

Table~\ref{tab:family} summarizes the objectives compared in our 2D toy experiments to isolate the impact of higher-order constraints on reconstruction and generation: MeanFlow, BiFM, SC-BiFM, JBiFM, JSC-BiFM, and FJBiFM. The table reports the anchors, higher-order terms, training ODE steps, and number of model evaluations per iteration for each objective. Specifically, SC variants initiate the backward query from the model's forward landing $\hat{\vz}_r$, whereas the remaining variants anchor at the analytic endpoint $\vz_r$, and FJBiFM mirrors the HO constraint on the forward side by evaluating $v_\theta(\hat{\vz}_r, r)$ against $v_\theta(\vz_r, r)$.

\begin{wraptable}{r}{0.6\textwidth}
	\centering
	\caption{The family of objectives under comparison for 2D toy experiments.}
	\label{tab:family}
	\setlength{\tabcolsep}{5pt}
	\renewcommand{\arraystretch}{1.15}
	\fitlinewidth{
	\begin{tabular}{lccccc}
		\toprule
		Objective & \makecell{Bidirectional\\Consistency} & \makecell{Higher-Order\\Terms} & \makecell{Anchors} & \makecell{{ODE-Steps}} & \makecell{Model-Evals} \\
		\midrule
		MeanFlow & $\times$ & $\times$ & - & - & 2 \\
		BiFM & \checkmark & $\times$ & $\vz_{t}, \vz_{r}$ & - & 3 \\
		SC-BiFM & \checkmark & $\times$ & $\vz_{t}$ & $\vz_{t} \rightarrow \hat{\vz}_{r}$ & 3 \\
		JSC-BiFM & \checkmark & \checkmark & $\vz_{t}$ & $\vz_{t} \rightarrow \hat{\vz}_{r} \rightarrow \hat{\vz}_{t}$ & 5 \\
		JBiFM & \checkmark & \checkmark & $\vz_{t}, \vz_{r}$ & $\vz_{r} \rightarrow \hat{\vz}_{t}$ & 5 \\
		FJBiFM & \checkmark & \checkmark & $\vz_{t}, \vz_{r}$ & $\vz_{t} \rightarrow \hat{\vz}_{r}$ & 5 \\
		\bottomrule
	\end{tabular}}
\end{wraptable}

Figure~\ref{fig:toy_frameworks} presents the 2D toy results across these variants. Among objectives without higher-order terms (BiFM and SC-BiFM), BiFM achieves strong generation while SC-BiFM achieves strong few-step reconstruction, but neither excels at both. Adding the self-forced HO term in JSC-BiFM degrades generation performance. Among the teacher-forced higher-order variants (JBiFM and FJBiFM), JBiFM achieves strong generation and reconstruction simultaneously, improving over FJBiFM in generation and over BiFM in reconstruction. Because $u_{\text{fwd}}$ already receives dense differential supervision from $\mathcal{L}_{\text{MF}}$ while $u_{\text{bwd}}$ is supervised only at a single endpoint by $\mathcal{L}_{\text{BiFM}}$, regularizing the backward landing $\hat{\vz}_t$ directly targets the main source of inversion drift. Taken together, the family forms a ladder of constraints: tying endpoint average velocities (BiFM), closing the round trip in latent space via zeroth-order self forcing (SC-BiFM), and matching instantaneous velocities across true and reached states (\ourmethod{}). Because only the final rung delivers strong generation and reconstruction together, we adopt \ourmethod{} as our main objective:
\begin{align}
	\mathcal{L}_{\text{JBiFM}}(\theta) = \mathcal{L}_{\text{MF}}(\theta) + \lambda(k) \big(\mathcal{L}_{\text{BiFM}}(\theta) + \mathcal{L}_{\text{HO}}(\theta)\big),
	\label{eq:main_objective}
\end{align}
where $\lambda(k)$ is a linear warm-up over training steps $k$, and \ourmethod{} reduces to BiFM when $\mathcal{L}_{\text{HO}}$ is omitted.

\paragraph{Training step and computational cost.} Each training iteration of \ourmethod{} requires five network evaluations without any additional Jacobian-vector products: (1) $u_{\text{fwd}} = u_\theta(\vz_t, t, h)$ and (2) its forward-mode JVP tangent for $\mathcal{L}_{\text{MF}}$, (3) the backward query $u_{\text{bwd}} = u_\theta(\vz_r, r, -h)$ shared between $\mathcal{L}_{\text{BiFM}}$ and \eqref{eq:reconstruction}, (4) the detached target velocity $v_\theta(\vz_t, t)$, and (5) the off-path velocity $v_\theta(\hat{\vz}_t, t)$ for $\mathcal{L}_{\text{HO}}$. Because the two higher-order evaluations are standard forward passes without JVPs and the target branch is detached, training overhead remains modest while inference requires zero extra evaluations.
\section{Experiments and Results}

\begin{table}[t]
	\begin{minipage}[t]{0.49\linewidth}
			\caption{ImageNet $256{\times}256$ generation with SiT-XL/2 (677M), without guidance after 400K iterations. The evaluation metrics are computed on 50K generated samples against 50K ImageNet validation samples. The best results are highlighted in bold.}
	\label{tab:imagenet_generation}
	\centering
	\small
	\fitlinewidth{
	\setlength{\tabcolsep}{5pt}
	\renewcommand{\arraystretch}{1.15}
	\begin{tabular}{clccccc}
		\toprule
		NFE & Objective & FID $\downarrow$ & sFID $\downarrow$ & IS $\uparrow$ & Precision $\uparrow$ & Recall $\uparrow$ \\
		\midrule
		\multirow{3}{*}{1} & MeanFlow & 23.18 & 9.75 & 57.6 & 0.47 & \textbf{0.66} \\
		& BiFM & 22.58 & 9.41 & 61.4 & 0.48 & 0.65 \\
		& \ourmethod{} & \textbf{21.74} & \textbf{9.37} & \textbf{64.0} & \textbf{0.49} & \textbf{0.66} \\
		\midrule
		\multirow{3}{*}{2} & MeanFlow & 18.71 & 9.07 & 69.2 & 0.53 & 0.64 \\
		& BiFM & 18.27 & 8.99 & 70.6 & 0.53 & \textbf{0.65} \\
		& \ourmethod{} & \textbf{17.62} & \textbf{8.78} & \textbf{72.7} & \textbf{0.54} & 0.64 \\
		\midrule
		\multirow{3}{*}{4} & MeanFlow & 16.55 & 8.66 & 75.0 & \textbf{0.55} & 0.63 \\
		& BiFM & 15.89 & 8.60 & \textbf{77.6} & \textbf{0.55} & \textbf{0.64} \\
		& \ourmethod{} & \textbf{15.76} & \textbf{8.41} & 76.8 & \textbf{0.55} & \textbf{0.64} \\
		\midrule
		\multirow{3}{*}{8} & MeanFlow & 16.07 & 8.58 & 76.1 & \textbf{0.56} & 0.63 \\
		& BiFM & 15.34 & 8.48 & 78.6 & \textbf{0.56} & \textbf{0.64} \\
		& \ourmethod{} & \textbf{14.92} & \textbf{8.29} & \textbf{79.3} & \textbf{0.56} & 0.63 \\
		\midrule
		\multirow{3}{*}{50} & MeanFlow & 15.75 & 8.57 & 76.1 & 0.54 & \textbf{0.64} \\
		& BiFM & 14.93 & 8.52 & 79.1 & \textbf{0.55} & \textbf{0.64} \\
		& \ourmethod{} & \textbf{14.67} & \textbf{8.35} & \textbf{79.8} & \textbf{0.55} & \textbf{0.64} \\
		\bottomrule
	\end{tabular}}

	\end{minipage}\hfill
	\begin{minipage}[t]{0.47\linewidth}
			\caption{ImageNet $256{\times}256$ inversion and reconstruction with SiT-XL/2 (677M). The evaluation metrics are computed across all 50,000 ImageNet validation images. NFE denotes the number of inversion steps and regeneration steps under the ground-truth class label. The best results are highlighted in bold. The VAE alone gives 25.0\,dB PSNR, 0.709 SSIM, and 0.141 LPIPS.}
	\label{tab:imagenet_reconstruction}
	\centering
	\small
	\fitlinewidth{
	\setlength{\tabcolsep}{5pt}
	\renewcommand{\arraystretch}{1.15}
	\begin{tabular}{llcccc}
		\toprule
		& & \multicolumn{4}{c}{NFE} \\
		\cmidrule(lr){3-6}
		Metric & Objective & 1 & 2 & 4 & 8 \\
		\midrule
		\multirow{3}{*}{PSNR $\uparrow$} & MeanFlow & 12.39 & 14.56 & 15.08 & 17.16 \\
		& BiFM & 11.97 & 11.99 & 14.84 & 19.56 \\
		& \ourmethod{} & \textbf{12.93} & \textbf{14.85} & \textbf{20.10} & \textbf{22.25} \\
		\midrule
		\multirow{3}{*}{SSIM $\uparrow$} & MeanFlow & \textbf{0.374} & 0.419 & 0.427 & 0.499 \\
		& BiFM & 0.327 & 0.325 & 0.447 & 0.598 \\
		& \ourmethod{} & 0.358 & \textbf{0.474} & \textbf{0.616} & \textbf{0.665} \\
		\midrule
		\multirow{3}{*}{LPIPS $\downarrow$} & MeanFlow & \textbf{0.526} & 0.491 & 0.459 & 0.376 \\
		& BiFM & 0.666 & 0.618 & 0.460 & 0.297 \\
		& \ourmethod{} & 0.589 & \textbf{0.390} & \textbf{0.244} & \textbf{0.198} \\
		\bottomrule
	\end{tabular}}
	\end{minipage}
\end{table}

We conduct a series of major experiments to evaluate the proposed method, \ourmethod{}, against baseline methods including MeanFlow \cite{meanflow} and BiFM \cite{bifm}. We train SiT-B/2, SiT-L/2, and SiT-XL/2 models on ImageNet $256{\times}256$ images using SD-VAE latents \cite{ldm}. Due to the unavailability of code for BiFM, we re-implement the method and train it from scratch following the training details provided in the original paper. We train all models from scratch for 400k iterations with a batch size of 256 and do not employ any pre-trained weights for the SiT models or classifier-free guidance during training. A training step of \ourmethod{} costs about 1.25 to 1.29 times that of BiFM. Additionally, we evaluate the reconstruction performance on the ImageNet validation set using PSNR, SSIM \cite{ssim}, and LPIPS \cite{lpips}, where all models invert with negative intervals.

We also evaluate the text-to-image generation performance of the models by adapting the SD3-Medium model \cite{sd3} into a few-step student model with MeanFlow, BiFM, and \ourmethod{} using LoRA \cite{lora}. We evaluate the performance of the distilled models on COCO-5K \cite{mscoco} using FID \cite{fid} and CLIP score \cite{clip}. Finally, we show the effectiveness of the proposed method in real-image editing using RF-Inversion \cite{rfinversion} and compare the performance of the distilled models against the SD3-Medium teacher model. The detailed training and evaluation settings are provided in Appendix~\ref{app:training}.

\subsection{ImageNet Experiments}
Table~\ref{tab:imagenet_generation} shows the performance of SiT-XL/2 models trained with MeanFlow, BiFM, and \ourmethod{} on ImageNet $256\times256$ images. Notably, \ourmethod{} achieves the best FID and sFID at every step count. The performance gap is more pronounced in the low-step regime, where \ourmethod{} achieves an FID of 21.74 to 14.92 for 1 to 8 steps, respectively. The improvement in performance is generally consistent across other metrics such as sFID and IS (except NFE=4) with comparable precision and recall.

\begin{wrapfigure}[27]{r}{0.5\textwidth}
	\centering
	\begin{subfigure}{\linewidth}
		\centering
		\includegraphics[width=\linewidth]{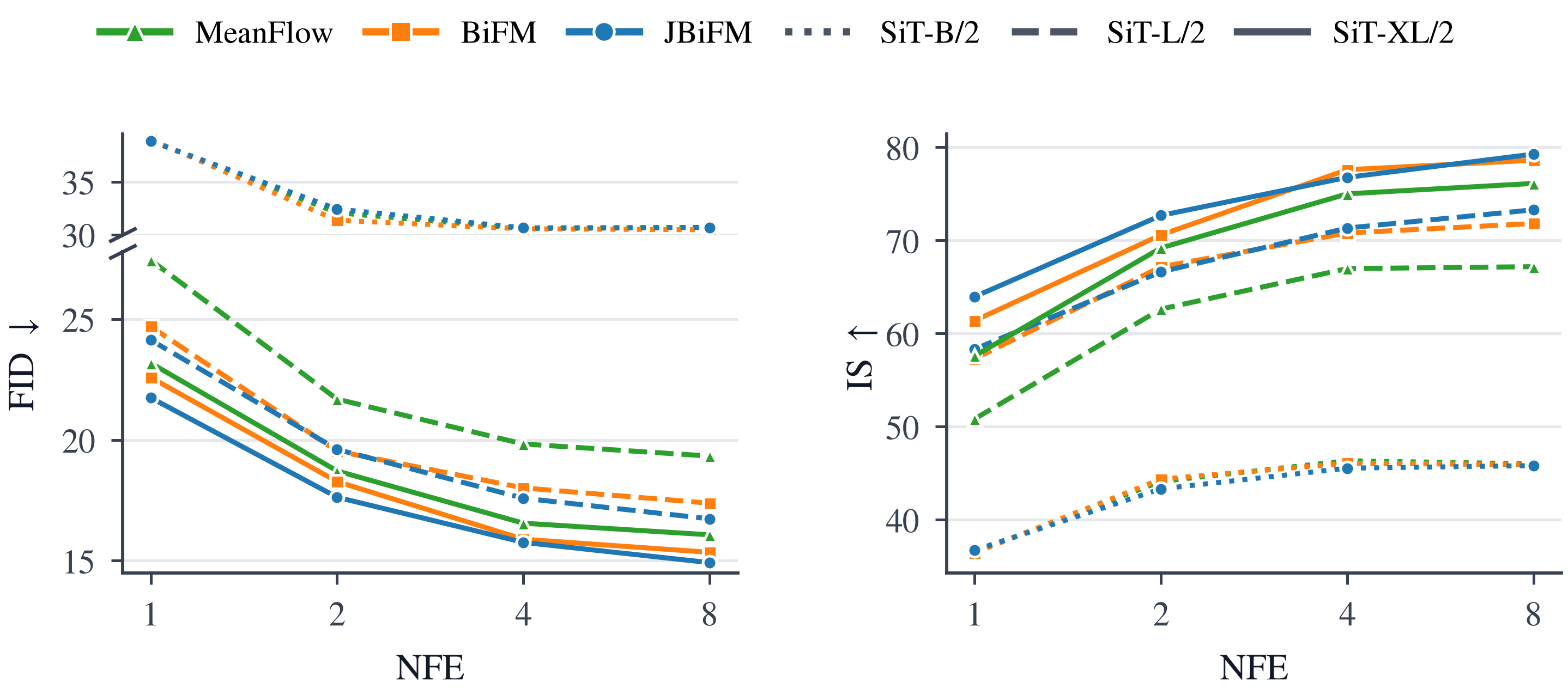}
		\caption{Generation}
		\label{fig:imagenet_generation}
	\end{subfigure}\par\vspace{4pt}
	\begin{subfigure}{\linewidth}
		\centering
		\includegraphics[width=\linewidth]{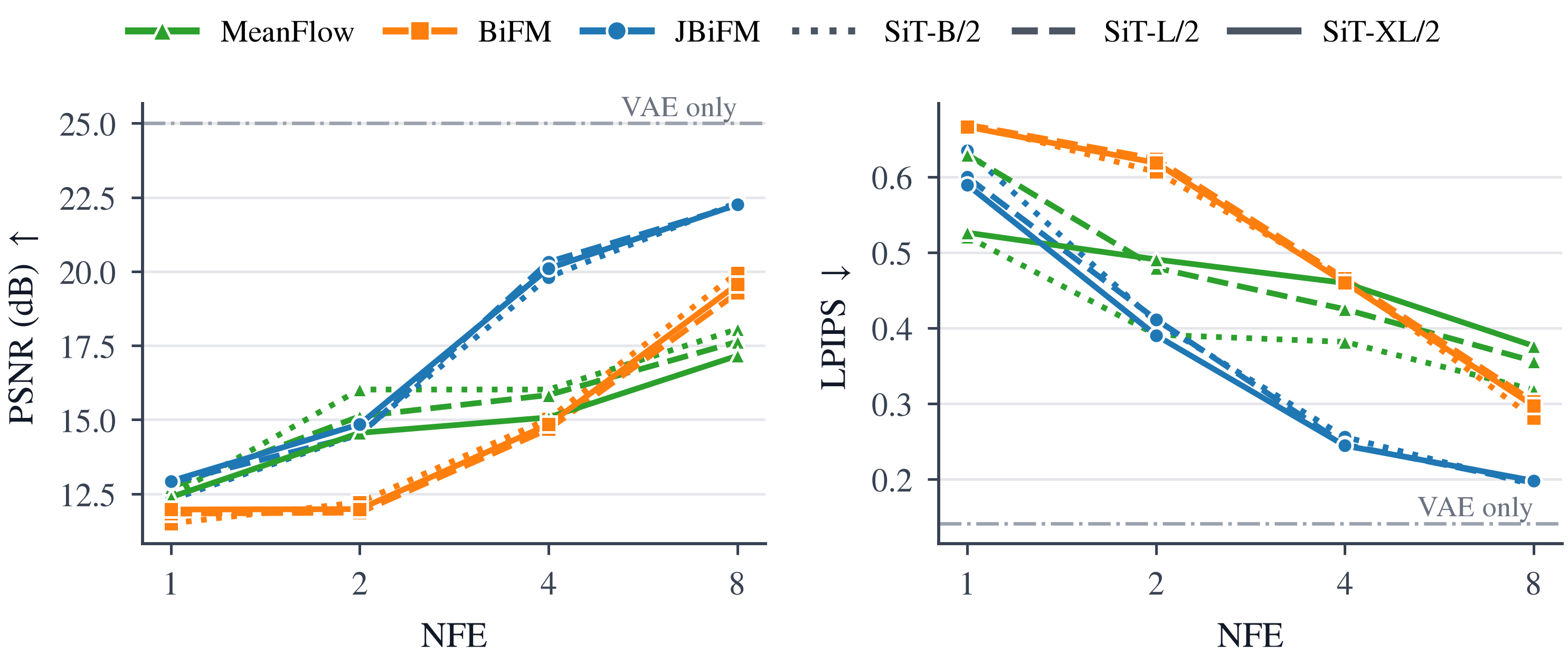}
		\caption{Inversion and reconstruction}
		\label{fig:imagenet_reconstruction}
	\end{subfigure}
	\caption{ImageNet $256\times256$ results across model sizes and step counts. The models are trained for 400K iterations without guidance. The generation metrics in (a) are computed on 50k generated samples against 50k ImageNet validation samples, and the reconstruction metrics in (b) against the 50k ImageNet validation images.}
	\label{fig:imagenet_sizes}
\end{wrapfigure}

Figure~\ref{fig:imagenet_generation} shows the performance of the methods across different model sizes and step counts. While the performance gains of \ourmethod{} are more pronounced for larger models such as SiT-L/2 and SiT-XL/2, all three methods demonstrate close performance for smaller models such as SiT-B/2. This may be attributed to the limited capacity of the smaller models, which may not be able to fully leverage the benefits of the proposed method. Similar to SiT-XL/2, the performance gap between \ourmethod{} and MeanFlow is more pronounced in the low-step regime, with a gradual increase in performance as the number of steps increases.

Table~\ref{tab:imagenet_reconstruction} shows the performance of SiT-XL/2 models trained with MeanFlow, BiFM, and \ourmethod{} on ImageNet $256\times256$ images for inversion and reconstruction. While it may seem like MeanFlow achieves the best performance at 1 step, all methods show poor reconstruction performance at this step count. The reconstruction performance of all models improves with an increasing number of steps, with \ourmethod{} achieving the best performance across all metrics for 2, 4, and 8 steps. At 4 and 8 steps, \ourmethod{} improves SSIM by 16.9 and 6.7 points and lowers LPIPS by 1.89 and 1.50 times compared to BiFM \cite{bifm}.

\begin{figure*}[t]
	\centering
	\includegraphics[width=\linewidth]{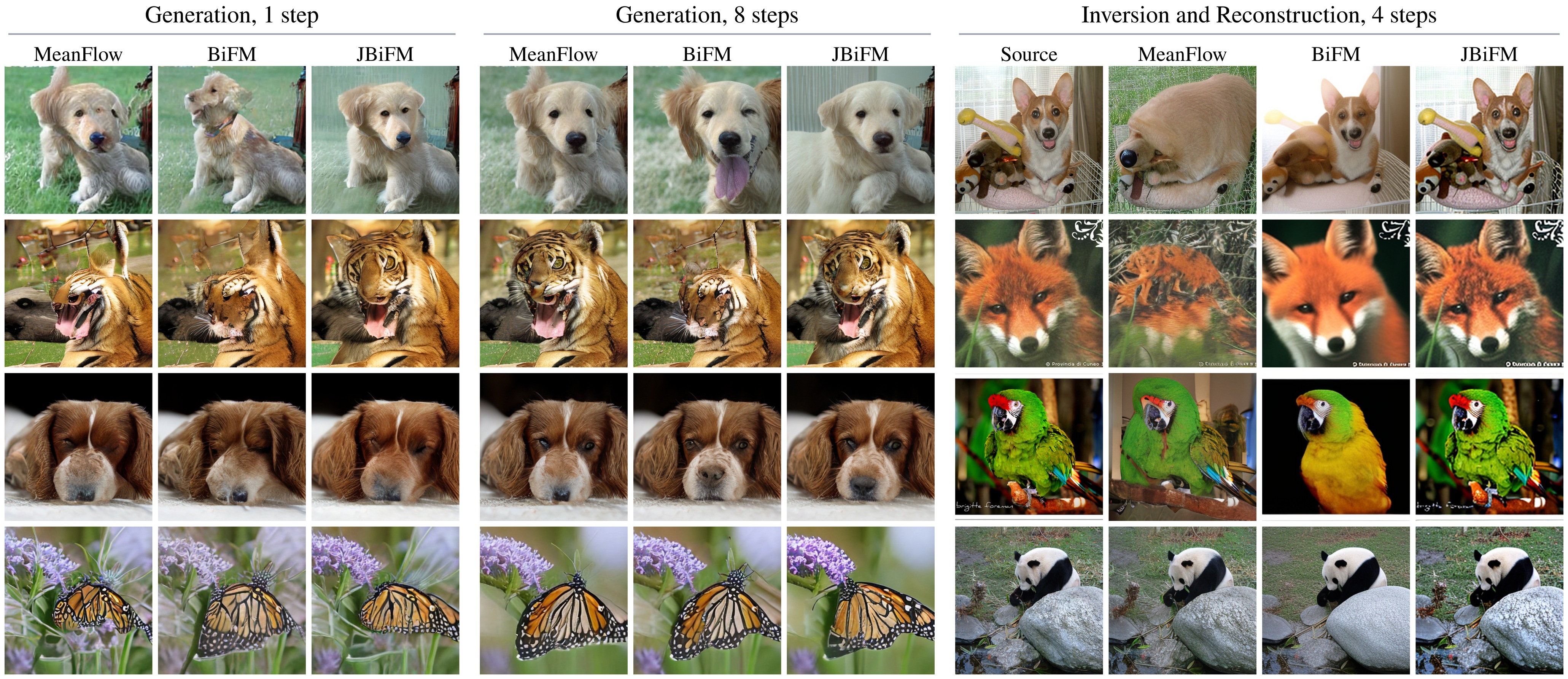}
	\caption{ImageNet $256\times256$ generation and reconstruction using SiT-XL/2 (677M).}
	\label{fig:imagenet_samples}
\end{figure*}

Figure~\ref{fig:imagenet_reconstruction} shows the performance of the methods across different model sizes and step counts. In general, all model sizes of BiFM and \ourmethod{} demonstrate very close performance. However, interestingly, the performance of MeanFlow models at 2, 4, and 8 steps deteriorates with increasing model size, with SiT-B/2 showing the best performance and SiT-XL/2 showing the worst. Among bidirectional consistency methods, \ourmethod{} demonstrates consistently strong and improved performance across all model sizes and step counts. Figure~\ref{fig:imagenet_samples} shows the qualitative results of the models for generation and reconstruction. Notably, \ourmethod{} generates higher-quality images with more details and fewer artifacts compared to the baseline methods. The reconstruction results of \ourmethod{} are also more faithful to the original images, with better preservation of textures and colors.

\subsection{Text-to-Image Generation}

\begin{wraptable}{r}{0.51\textwidth}
	\caption{COCO-5K generation for the principled few-step text-to-image distillation of SD3. Our few-step models are trained with adaptive weighting $p = 0.75$ for 32K steps. The guidance value is set to 4. At each NFE, the best value is in bold and the second best is underlined, decided on unrounded values.}
	\label{tab:sd3_prc}
	\centering
	\footnotesize
	\renewcommand{\arraystretch}{1.15}
	\fitlinewidth{
	\setlength{\tabcolsep}{3pt}
	\begin{tabular}{lcccccc}
		\toprule
		Model & NFE & FID $\downarrow$ & sFID $\downarrow$ & CLIP $\uparrow$ & Precision $\uparrow$ & Recall $\uparrow$ \\
		\midrule
		SD3-Medium & 28 & 26.98 & 87.44 & 26.76 & 0.73 & 0.43 \\
		\midrule
		SD3-Medium & 8 & 28.67 & \textbf{88.36} & \textbf{27.17} & 0.65 & 0.39 \\
		MeanFlow & 8 & \underline{26.86} & 91.43 & 26.12 & \underline{0.73} & \textbf{0.43} \\
		BiFM & 8 & 27.01 & 91.16 & 26.13 & 0.72 & \underline{0.43} \\
		\ourmethod{} & 8 & \textbf{26.68} & \underline{90.79} & \underline{26.24} & \textbf{0.73} & 0.42 \\
		\midrule
		MeanFlow & 4 & 27.61 & 91.24 & \underline{26.41} & 0.69 & 0.42 \\
		BiFM & 4 & \underline{26.34} & \underline{90.12} & 26.36 & \underline{0.70} & \underline{0.44} \\
		\ourmethod{} & 4 & \textbf{25.39} & \textbf{89.94} & \textbf{26.41} & \textbf{0.72} & \textbf{0.46} \\
		\midrule
		MeanFlow & 2 & \underline{32.80} & 92.11 & 26.39 & 0.57 & 0.39 \\
		BiFM & 2 & 33.00 & \underline{91.97} & \underline{26.42} & \underline{0.58} & \underline{0.39} \\
		\ourmethod{} & 2 & \textbf{28.32} & \textbf{91.06} & \textbf{26.47} & \textbf{0.63} & \textbf{0.43} \\
		\midrule
		MeanFlow & 1 & 62.34 & 97.64 & 26.05 & 0.26 & 0.30 \\
		BiFM & 1 & \underline{57.02} & \underline{96.43} & \textbf{26.14} & \underline{0.30} & \underline{0.32} \\
		\ourmethod{} & 1 & \textbf{49.50} & \textbf{95.63} & \underline{26.09} & \textbf{0.36} & \textbf{0.36} \\
		\bottomrule
	\end{tabular}}
\end{wraptable}
To demonstrate the effectiveness of \ourmethod{} in text-to-image generation, we adapt Stable Diffusion 3 (SD3) \cite{sd3} into a few-step student model using LoRA \cite{lora}. We update the MMDiT architecture of SD3-Medium to embed timestep interval and guidance information into the model. We train the student models using MeanFlow, BiFM, and \ourmethod{} for 32K iterations with a batch size of 32 on one million samples from the Recap-DataComp-1B \cite{recapdatacomp} dataset. In the MeanFlow \cite{meanflow} objective, we employ the marginals from the frozen pretrained SD3-Medium model as the teacher instead of analytical velocity. The models are trained on 512$\times$512 images with an effective guidance range of $[1, 4]$ and adaptive weighting of $p = 0.75$ for generation and $p = 1$ for editing. All evaluations are conducted at 512$\times$512 resolution. We follow the guidance formulation from MeanFlow \cite{meanflow}.

\begin{figure*}[t]
	\centering
	\includegraphics[width=\linewidth]{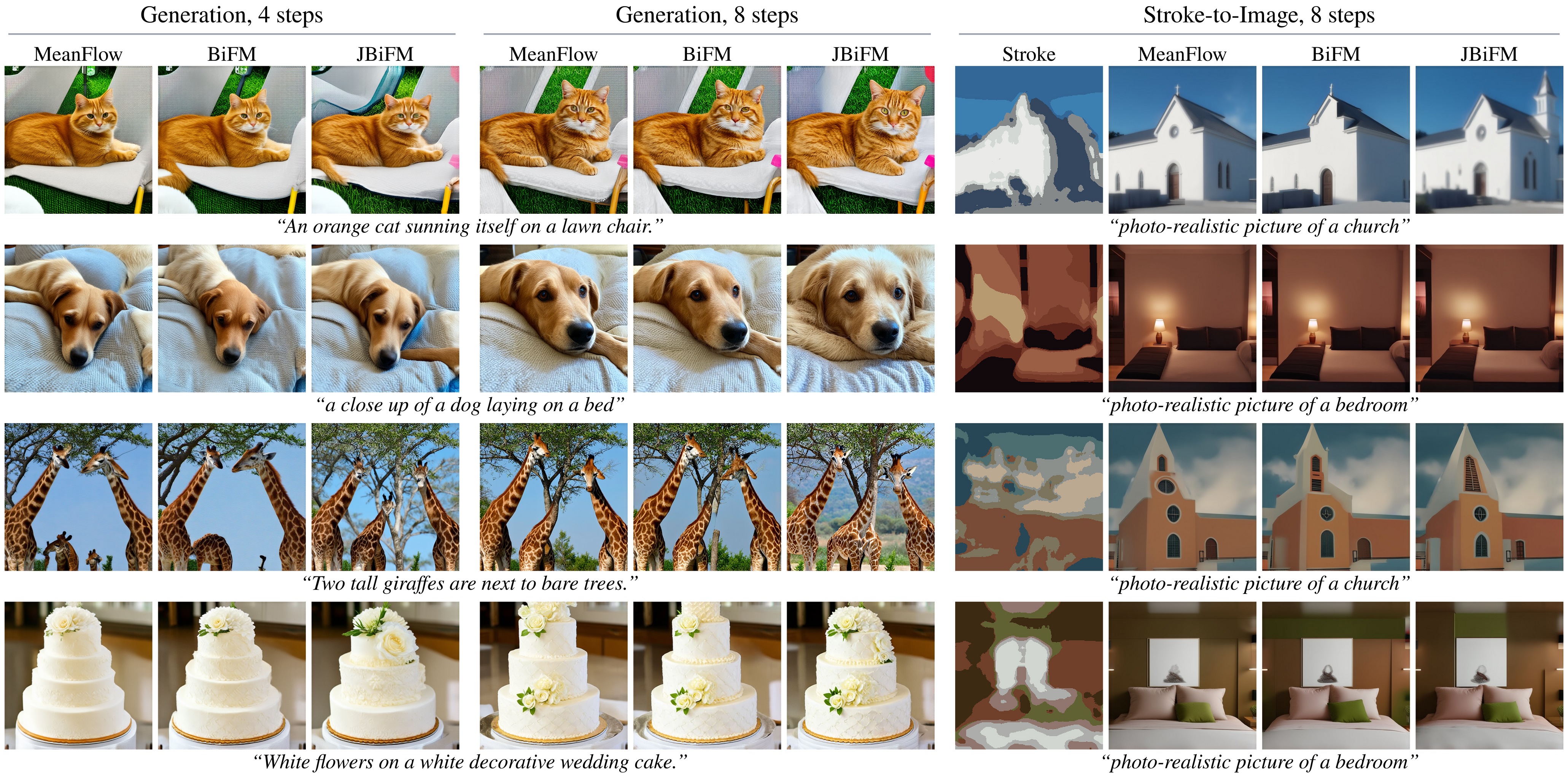}
	\caption{Text-to-image generation and stroke-to-image editing using principled few-step distillation of SD3-Medium. The models are trained for 32K iterations with adaptive weighting $p = 1$ and inference is performed with guidance of 4. Additional samples are provided in Appendix~\ref{app:samples}.}
	\label{fig:sd3_samples}
\end{figure*}

Table~\ref{tab:sd3_prc} shows the performance comparison of the principled few-step text-to-image models distilled from SD3 \cite{sd3} using MeanFlow, BiFM, and \ourmethod{} across different NFEs with a guidance value of 4. Notably, \ourmethod{} achieves the best FID, sFID, precision, and recall for NFEs of 1, 2, and 4 among all few-step models. For an NFE of 8, \ourmethod{} achieves the best FID and precision, while SD3-Medium achieves the best sFID and CLIP score. The gap is largest at 1 and 2 steps, where \ourmethod{} lowers FID by 7.52 and 4.48 over the next-best few-step model, and narrows as all models approach the teacher at 8 steps. In one-step generation, all methods show significant degradation, with FID values almost doubling compared to 2-step generation alongside lower precision and recall.

\begin{wraptable}[18]{r}{0.47\textwidth}
	\caption{PIE-Bench \cite{pnpinversion} evaluation of the principled few-step text-to-image distillation of SD3. SD3-Medium \cite{sd3} employs a CFG of 4, while our few-step models employ a guidance embedding value of 4. The models are trained with adaptive weighting $p = 1.0$. At each NFE, the best value is in bold and the second best is underlined, decided on unrounded values.}
	\label{tab:piebench}
	\centering
	\footnotesize
	\setlength{\tabcolsep}{5pt}
	\renewcommand{\arraystretch}{1.15}
	\fitlinewidth{
	\begin{tabular}{lccccc}
		\toprule
		Model & NFE & LPIPS $\downarrow$ & PSNR $\uparrow$ & SSIM $\uparrow$ & CLIP $\uparrow$ \\
		\midrule
		SD3-Medium & 28 & 0.203 & 17.58 & 0.745 & 24.28 \\
		\midrule
		SD3-Medium & 16 & 0.211 & 17.81 & 0.740 & \textbf{24.04} \\
		MeanFlow & 16 & 0.188 & 18.48 & 0.757 & 23.24 \\
		BiFM & 16 & \underline{0.167} & \underline{18.70} & \underline{0.776} & \underline{23.25} \\
		\ourmethod{} & 16 & \textbf{0.149} & \textbf{19.28} & \textbf{0.792} & 23.07 \\
		\midrule
		SD3-Medium & 8 & 0.229 & 17.95 & 0.723 & \textbf{23.44} \\
		MeanFlow & 8 & 0.211 & 18.46 & 0.732 & \underline{22.72} \\
		BiFM & 8 & \underline{0.170} & \underline{19.04} & \underline{0.771} & 22.70 \\
		\ourmethod{} & 8 & \textbf{0.150} & \textbf{19.67} & \textbf{0.783} & 22.54 \\
		\midrule
		SD3-Medium & 4 & 0.265 & 17.23 & 0.697 & \underline{21.85} \\
		MeanFlow & 4 & 0.276 & 17.83 & 0.692 & 21.38 \\
		BiFM & 4 & \underline{0.233} & \underline{18.67} & \textbf{0.720} & \textbf{21.88} \\
		\ourmethod{} & 4 & \textbf{0.225} & \textbf{19.01} & \underline{0.720} & 21.63 \\
	\bottomrule
	\end{tabular}}
\end{wraptable}
Table~\ref{tab:piebench} shows the image-editing performance on the PIE-Bench \cite{pnpinversion} dataset using RF-Inversion \cite{rfinversion} with the few-step distilled models. Notably, \ourmethod{} achieves improved background preservation among few-step models with the best LPIPS and PSNR at every step count and the best SSIM at 8 and 16 steps. The gap in performance between these methods is more pronounced around the 8-step regime, where \ourmethod{} achieves 0.150 LPIPS, 19.67 PSNR, and 0.783 SSIM compared to BiFM's 0.170 LPIPS, 19.04 PSNR, and 0.771 SSIM. As BiFM releases no code and published image editing methods employ different backbones and inversion protocols, we compare the objectives on one backbone under one protocol. Figure~\ref{fig:sd3_samples} and Figure~\ref{fig:teaser} show the qualitative results of the few-step distilled models for text-to-image generation, image editing, and stroke-to-image generation. The appendix provides additional qualitative and quantitative experiments, results, and experimental settings.
\section{Related Work}
\label{sec:related}
\quad \textbf{Diffusion and Flow Matching.} Over the past few years, diffusion models \cite{ddpm,ddim,score-based-generative-modeling} and flow matching models \cite{flow,rectifiedflow,stochasticinterpolants} have demonstrated great success in generative modeling, enabling the synthesis of high-quality images. These models iteratively refine a noisy input to produce a clean output from the target distribution. With the advent of transformer-based architectures \cite{dit, sit, uvit} and scaling up to large datasets, models such as Stable Diffusion \cite{ldm}, Stable Diffusion XL \cite{sdxl}, Flux \cite{flux}, and SD3 \cite{sd3} have achieved remarkable results in text-to-image generation. However, the iterative nature of these models often leads to slow inference, motivating research into faster sampling methods.

\textbf{Few-Step Image Generation.} To accelerate the sampling process, several approaches have been proposed exploring strategies such as employing different samplers \cite{ddim, dpm-solver}, distillation \cite{progressive-distillation,alignyourflow}, etc. Among these works, principled few-step generation methods such as Consistency Models \cite{consistency-models,ict,scm,consistencyfm}, Flow Map methods \cite{flowmapmatching,flowmaps-selfdistillation,shortcut-models,imm} and MeanFlow \cite{meanflow} employ theoretically grounded training objectives to enable high-quality generation in a few steps. Consistency Models \cite{consistency-models} impose consistency constraints on the model's predictions across different time steps encouraging the model to generate the same endpoints from different starting points. Flow Map methods \cite{flowmapmatching,flowmaps-selfdistillation,shortcut-models,imm} are designed to learn flow maps i.e., mappings between arbitrary time points, allowing the model to traverse large time intervals directly. MeanFlow \cite{meanflow} parameterizes the average velocity over any time interval, enabling strong one- and few-step generation from scratch. However, these methods primarily focus on forward generation, with Flow Map Matching \cite{flowmapmatching} only demonstrating inversion qualitatively even though it learns the inverse map. 

\textbf{Inversion and Editing.} The strong generation capabilities of diffusion and flow matching models have also been leveraged for image editing tasks. Training-free editing methods rely on techniques such as DDIM inversion \cite{ddim} to map real images into the latent space along a deterministic trajectory before applying desired edits. Building on this, methods such as Prompt-to-Prompt \cite{prompt2prompt} and PnP-Features \cite{pnpfeatures} further enhance editing capabilities by manipulating intermediate attention and feature maps during generation, allowing for more precise structural control over the output. Additionally, to address the drift that occurs during inversion, several methods have been proposed to improve the inversion process by employing per-step optimization \cite{nulltext}, exactly invertible or higher-order samplers \cite{edict,rfsolver}, trajectory corrections \cite{pnpinversion,rfinversion}, auxiliary inversion networks \cite{swiftedit,icd}, and specialized few-step inversion heuristics \cite{renoise,turboedit}. To enable few-step editing, Bidirectional Flow Matching (BiFM) \cite{bifm} exploits the symmetry of MeanFlow to train a single network capable of both few-step generation and inversion. Specifically, BiFM ties the forward and backward average velocities over the same interval, allowing the model to perform both tasks effectively. 

\textbf{Exposure Bias, Self-Forcing, and Consistency at Self-Generated States.} Exposure bias arises during inference where models trained on ground-truth inputs are sampled on their own outputs, leading to a mismatch between training and sampling distributions. This phenomenon has been studied in sequence models \cite{scheduledsampling} and diffusion samplers \cite{ning2023input}. Self-Forcing \cite{selfforcing} addresses this issue by training autoregressive video diffusion models on their own rollouts, mitigating exposure bias. While not explicitly designed to reduce exposure bias, prior flow map methods such as Lagrangian Self-Distillation (LSD) \cite{flowmaps-selfdistillation} and Terminal Velocity Matching (TVM) \cite{tvm} also incorporate self-generated states during training, where the model's velocity at the end point of its own flow map serves as the target for the time derivative of the flow map. On the other hand, Flow Map Matching \cite{flowmapmatching} explores round-trip consistency by training the model to map from a self-generated state back to the original state along with velocity matching. Finally, similar to BiFM \cite{bifm}, Bidirectional Consistency Models \cite{bcm} enable the network to learn both generation and inversion, while also employing self-generated states. 

The higher order terms in our objectives differ from these prior works in different aspects. Rather than formulating a new Lagrangian or Eulerian flow map objective, we build on MeanFlow \cite{meanflow} which is closely related to the Eulerian flow map objective, and BiFM \cite{bifm} which adds bidirectional consistency constraints to MeanFlow enabling the model to learn both generation and inversion. In self-forcing objectives such as SC-BiFM and JSC-BiFM, a round trip self-consistency constraint is imposed during training, as in Flow Map Matching \cite{flowmapmatching}. However, our objectives have two key distinctions from Flow Map Matching. First, Flow Map Matching matches the instantaneous velocity at the end of the round trip with the analytical velocity, whereas JSC-BiFM matches it with the model's own instantaneous velocity at the interpolant. Second, our objectives always retain the MeanFlow objective, whereas the direct training objective of Flow Map Matching is based on the Lagrangian flow map objective.\\

\noindent With $X_{t \to r}(\vz) = \vz - h\, u_\theta(\vz, t, h)$, $X_{r \to t}(\vz) = \vz + h\, u_\theta(\vz, r, -h)$ and $\hat{\vz}_r = X_{t \to r}(\vz_t)$, the direct training objective of Flow Map Matching reads
\begin{align}
    \mathcal{L}_{\text{FMM}} = \big\| X_{r \to t}(\hat{\vz}_r) - \vz_t \big\|^2 + \big\| \partial_t X_{r \to t}(\hat{\vz}_r) - \vv^\star \big\|^2,
\end{align}
whereas JSC-BiFM detaches the forward step in $\hat{\vz}_r$ and, with $\hat{u}_{\text{bwd}} = u_\theta(\hat{\vz}_r, r, -h)$ and $\hat{\vz}_t = \hat{\vz}_r + h\, \hat{u}_{\text{bwd}}$, minimizes
\begin{align}
\begin{aligned}
    \mathcal{L}_{\text{JSC-BiFM}} &= \mathcal{L}_{\text{MF}} + D\big(\mathrm{sg}(u_{\text{fwd}}) - \hat{u}_{\text{bwd}}\big) \\
    &\quad + D\big(\mathrm{sg}[v_\theta(\vz_t, t)] - v_\theta(\hat{\vz}_t, t)\big),
\end{aligned}
\end{align}
and SC-BiFM omits the last term.\\

JBiFM and FJBiFM objectives evaluate the model's instantaneous velocity at the state reached by its own step from a ground-truth interpolant. While this resembles LSD and TVM, it should be noted that these methods employ the instantaneous velocity at the end point of the flow map as a frozen target for the time derivative of the flow map, and they are formulated for the generation direction, i.e., noise to data. In contrast, our objectives are designed for bidirectional models, where we train the velocity at the reached state toward the model's detached velocity at the ground-truth interpolant at the same time. This encourages the local flow at the reached state to agree with that at the true state, in addition to the MeanFlow and BiFM objectives.\\

\noindent LSD and TVM minimize
\begin{align}
    \big\| \partial_r X_{t \to r}(\vz_t) - \mathrm{sg}[v_\theta(\hat{\vz}_r, r)] \big\|^2 + \big\| v_\theta(\vz_r, r) - \vv^\star \big\|^2,
\end{align}
where $\vv^\star$ is the analytical velocity, whereas the higher order terms of \ourmethod{} and FJBiFM are
\begin{align}
\begin{aligned}
    &D\big(\mathrm{sg}[v_\theta(\vz_t, t)] - v_\theta(\vz_r + h\, u_{\text{bwd}}, t)\big), \\
    &D\big(\mathrm{sg}[v_\theta(\vz_r, r)] - v_\theta(\vz_t - h\, u_{\text{fwd}}, r)\big).
\end{aligned}
\end{align}
\section{Conclusion}
\label{sec:conclusion}
In this paper, we investigated how bidirectional average-velocity models should be trained at the off-path states visited during inversion. While BiFM and MeanFlow rely strictly on teacher forcing and never observe states reached by the model's own steps, pure self forcing removes this mismatch at the cost of unanchoring from the data manifold and degrading generation. We introduced \ourmethod{}, which extends BiFM with a single teacher-forced higher-order term that aligns the instantaneous velocity at the state reached by the model's backward step with the field at the true state. On ImageNet $256{\times}256$, \ourmethod{} improves reconstruction over BiFM across all model scales and strengthens generation at larger scales. When distilling SD3-Medium, \ourmethod{} achieves the strongest few-step FID and best background preservation in real-image editing over MeanFlow and BiFM. 

\clearpage
\beginappendix
\section{Theoretical Analysis and Proofs}
\label{app:proofs}

This appendix provides detailed proofs of the propositions presented in Section~\ref{sec:method} and elaborates on the theoretical properties of the higher-order consistency constraints. Throughout, we denote the time interval by $h = t - r \ge 0$. 

\paragraph{Notation.} At a fixed time $t$, we write the instantaneous velocity field as $v_\theta(\vz) = u_\theta(\vz, t, 0) \colon \mathbb{R}^d \to \mathbb{R}^d$. We assume that $v_\theta$ is three times continuously differentiable in a neighborhood around $\vz_t$, and asymptotic notation $\mathcal{O}(\cdot)$ denotes a term bounded by a constant times its argument as the perturbation $\vdelta$ goes to zero. At state $\vz_t$, $\mJ_v(\vz_t) \in \mathbb{R}^{d \times d}$ denotes the Jacobian of $v_\theta$, with entries $[\mJ_v]_{ij} = \partial v_i / \partial z_j$, and $\bm{H}_v$ denotes its Hessian at $\vz_t$, whose action on two vectors $\bm{a}, \bm{b} \in \mathbb{R}^d$ is the vector $\bm{H}_v[\bm{a}, \bm{b}]$ with entries $\sum_{j,k} \frac{\partial^2 v_i}{\partial z_j\, \partial z_k}\, a_j b_k$.


\subsection{Setup for Higher-Order Consistency}
\label{app:proof_identity}
Recall from Eqn.~\eqref{eq:zt_zr} that states along the linear interpolation path satisfy $\alpha_s = 1 - s$ and $\sigma_s = s$. Evaluating the difference between endpoints gives
\begin{align}
\begin{aligned}
    \vz_t - \vz_r \;&=\; (\alpha_t - \alpha_r)\, \vx \;+\; (\sigma_t - \sigma_r)\, \vepsilon \\
    &=\; (r - t)\, \vx \;+\; (t - r)\, \vepsilon \\
    &=\; h\, (\vepsilon - \vx) \;=\; h\, \vv^\star,
\end{aligned}
\end{align}
where $\vv^\star = \vepsilon - \vx$ is the constant analytical velocity defined in Eqn.~\eqref{eq:v_star}. Using the teacher-forced backward reconstruction $\hat{\vz}_t \triangleq \vz_r + h\, u_{\text{bwd}}$ from Eqn.~\eqref{eq:reconstruction}, the difference from the true state is
\begin{align}
\begin{aligned}
    \hat{\vz}_t - \vz_t \;&=\; \big(\vz_r + h\, u_{\text{bwd}}\big) - \big(\vz_r + h\, \vv^\star\big) \\
    &=\; h\, \big( u_{\text{bwd}} - \vv^\star \big),
\end{aligned}
\end{align}
which establishes Eqn.~\eqref{eq:identity}. The pair $\vz_t, \vz_r$ is built from one sample $(\vx, \vepsilon)$ and does not lie on one trajectory of the marginal ODE. An exact backward step of the marginal flow from $\vz_r$ therefore lands at $\Phi_{r \to t}(\vz_r)$, where $\Phi$ is the flow map of the marginal ODE, and this point in general differs from $\vz_t$. We call this gap between the analytical interpolant and the marginal flow the drift. Standard training queries the model only at interpolant states such as $\vz_t$ and $\vz_r$, while inversion and reconstruction query it at the states its own steps reach, such as $\hat{\vz}_t$. Training never sees these reconstructed states, which is the exposure bias known for diffusion samplers \cite{ning2023input}. The higher-order consistency term $\mathcal{L}_{\text{HO}}$ in Eqn.~\eqref{eq:ho} enforces local flow agreement at the reconstructed state $\hat{\vz}_t$ by comparing the instantaneous velocity at $\hat{\vz}_t$ with that at $\vz_t$. It trains the field at a state that the model's own backward step produces, while the step itself starts from the ground-truth state $\vz_r$.


\subsection{Teacher-forced Higher-Order Consistency}
\paragraph{BiFM.} In the BiFM objective \cite{bifm}, two timesteps $t$ and $r$ are sampled independently and ordered such that $t \geq r$. The model is queried at both endpoints for the forward and backward velocities, $u_{\text{fwd}} = u_\theta(\vz_t, t, h)$ and $u_{\text{bwd}} = u_\theta(\vz_r, r, -h)$. The BiFM loss enforces agreement between these two velocities over the interval $h$.

\paragraph{JBiFM.} In the proposed JBiFM objective, we additionally compute the reconstructed state $\hat{\vz}_t = \vz_r + h\, u_{\text{bwd}}$ and evaluate the instantaneous velocity at this reconstructed state, $v_\theta(\hat{\vz}_t, t)$. The higher-order consistency term $\mathcal{L}_{\text{HO}}$ then penalizes the difference between this velocity and the model's velocity at the true state, $v_\theta(\vz_t, t)$, enforcing local flow agreement at the reconstructed state. This term trains the field at the state that the model's own backward step reaches, which training on interpolant states never visits.

\paragraph{FJBiFM.} The FJBiFM objective changes the reconstructed state from backward i.e., $r \rightarrow t$ to forward i.e., $t \rightarrow r$. The reconstructed state is $\hat{\vz}_r = \vz_t - h\, u_{\text{fwd}}$, and the higher-order consistency term evaluates the difference between $v_\theta(\hat{\vz}_r, r)$ and $v_\theta(\vz_r, r)$. This variant enforces local flow agreement at the forward-reconstructed state, providing an alternative perspective on higher-order consistency.


\subsection{Self-Consistent Higher-Order Consistency}
\paragraph{SC-BiFM.}\label{app:proof_roundtrip} In the self-consistent formulation, the forward step starting from $\vz_t$ arrives at the predicted clean state $\hat{\vz}_r = \vz_t - h\, u_{\text{fwd}}$. The backward step then queries the network from this predicted state to return to time $t$, yielding $\hat{\vz}_t = \hat{\vz}_r + h\, \hat{u}_{\text{bwd}}$, where $\hat{u}_{\text{bwd}} = u_\theta(\hat{\vz}_r, r, -h)$. Because it starts from $\hat{\vz}_r$, this backward velocity differs from the BiFM backward velocity $u_{\text{bwd}} = u_\theta(\vz_r, r, -h)$. Substituting $\hat{\vz}_r$ into the expression for $\hat{\vz}_t$ gives
\begin{align}
\begin{aligned}
    \hat{\vz}_t \;&=\; \big(\vz_t - h\, u_{\text{fwd}}\big) \;+\; h\, \hat{u}_{\text{bwd}} \\
    &=\; \vz_t \;+\; h\, \big( \hat{u}_{\text{bwd}} - u_{\text{fwd}} \big).
\end{aligned}
\end{align}
Subtracting $\vz_t$ from both sides, the round-trip reconstruction error is
\begin{align}
    \hat{\vz}_t - \vz_t \;=\; h\, \big( \hat{u}_{\text{bwd}} - u_{\text{fwd}} \big).
    \label{eq:roundtrip_identity}
\end{align}
For any non-trivial interval where $t \ne r$ (so $h > 0$), the round trip closes exactly ($\hat{\vz}_t = \vz_t$) if and only if $\hat{u}_{\text{bwd}} = u_{\text{fwd}}$. Unlike Eqn.~\eqref{eq:identity}, where the clean state $\vz_r$ and the target velocity $\vv^\star$ are fixed by the ground-truth data interpolant, both directions in \eqref{eq:roundtrip_identity} are parameterized by the learned network.

\paragraph{JSC-BiFM.} The JSC-BiFM objective adds a higher-order consistency term on top of SC-BiFM. The reconstructed state $\hat{\vz}_t$ is obtained from the self-consistent round trip, and the higher-order term penalizes the difference between $v_\theta(\hat{\vz}_t, t)$ and $v_\theta(\vz_t, t)$. This encourages the model to produce consistent velocities at the reconstructed state, and it trains the field at the self-generated round-trip state.


\subsection{Taylor Expansion of Velocity Differences}
Both higher-order consistency terms evaluate differences of the form $\|v_\theta(\vz_t + \vdelta) - v_\theta(\vz_t)\|^2$, where $\vdelta = h\, \bm{e}$ represents a state disagreement vector scaled by interval length $h$. We expand this expression around $\vz_t$ for a general perturbation $\vdelta$. Taylor's theorem applied to $v_\theta$ around $\vz_t$ gives
\begin{align}
\begin{aligned}
    \bm{g} \;&\triangleq\; v_\theta(\vz_t + \vdelta) - v_\theta(\vz_t) \\
    &=\; \mJ_v(\vz_t)\, \vdelta \;+\; \tfrac{1}{2} \bm{H}_v[\vdelta, \vdelta] \;+\; \bm{R},
\end{aligned}
\label{eq:app_taylor}
\end{align}
with remainder bounded by $\|\bm{R}\| = \mathcal{O}(\|\vdelta\|^3)$. Truncating the second-order and higher terms yields Eqn.~\eqref{eq:taylor}, since $\|\bm{H}_v[\vdelta, \vdelta]\| \le \|\bm{H}_v\|\, \|\vdelta\|^2$. \\

\noindent{}We define $\bm{A} \triangleq \mJ_v(\vz_t)\, \vdelta$ and $\bm{B} \triangleq \tfrac{1}{2} \bm{H}_v[\vdelta, \vdelta]$. The squared norm then expands as
\begin{align}
\begin{aligned}
    \|\bm{g}\|^2 \;&=\; \|\bm{A}\|^2 \;+\; 2 \langle \bm{A}, \bm{B} \rangle \;+\; \|\bm{B}\|^2 \\
    &\quad +\; 2 \langle \bm{A} + \bm{B}, \bm{R} \rangle \;+\; \|\bm{R}\|^2.
\end{aligned}
\end{align}
Because $\|\bm{A}\| = \mathcal{O}(\|\vdelta\|)$, $\|\bm{B}\| = \mathcal{O}(\|\vdelta\|^2)$, and $\|\bm{R}\| = \mathcal{O}(\|\vdelta\|^3)$, the final three terms are bounded by $\mathcal{O}(\|\vdelta\|^4)$. Collecting terms gives
\begin{align}
\begin{aligned}
    \|\bm{g}\|^2 \;&=\; \|\mJ_v(\vz_t)\, \vdelta\|^2 \;+\; \big\langle \mJ_v(\vz_t)\, \vdelta,\, \bm{H}_v[\vdelta, \vdelta] \big\rangle \\
    &\quad +\; \mathcal{O}(\|\vdelta\|^4).
\end{aligned}
\label{eq:app_square}
\end{align}
Substituting $\vdelta = h\, \bm{e}$ and utilizing the linearity of $\mJ_v$ and bilinearity of $\bm{H}_v$, we obtain
\begin{align}
\begin{aligned}
    \|\bm{g}\|^2 \;&=\; h^2 \|\mJ_v(\vz_t)\, \bm{e}\|^2 \;+\; h^3 \big\langle \mJ_v(\vz_t)\, \bm{e},\, \bm{H}_v[\bm{e}, \bm{e}] \big\rangle \\
    &\quad +\; \mathcal{O}(h^4 \|\bm{e}\|^4).
\end{aligned}
\label{eq:app_orders}
\end{align}
For small $h$, the leading term dominates, because the Cauchy-Schwarz inequality bounds the $h^3$ term by $h^3 \|\mJ_v(\vz_t)\|\, \|\bm{H}_v\|\, \|\bm{e}\|^3$. To leading order, the higher order term therefore penalizes the disagreement $\bm{e}$ through the Jacobian as $h^2 \|\mJ_v(\vz_t)\, \bm{e}\|^2$, and it does not penalize the components of $\bm{e}$ in the null space of $\mJ_v(\vz_t)$. When $t = r$, the interval vanishes ($h = 0$), implying $\vdelta = \bm{0}$ and $\bm{g} = \bm{0}$. 


\subsection{Proof of Proposition~1}
\label{app:proof_ho}
Using the established Taylor expansion, we derive the first-order form of the teacher-forced higher-order consistency term stated in Proposition~\ref{prop:ho_teacher}. From Appendix \ref{app:proof_identity}, the reconstruction error is $\vdelta = \hat{\vz}_t - \vz_t = h\,(u_{\text{bwd}} - \vv^\star)$. Substituting this perturbation into the Taylor expansion \eqref{eq:app_taylor} yields
\begin{align}
\begin{aligned}
    v_\theta(\hat{\vz}_t, t) - v_\theta(\vz_t, t) \;&=\; \mJ_v(\vz_t)\, \vdelta \;+\; \tfrac{1}{2}\bm{H}_v[\vdelta, \vdelta] \;+\; \bm{R} \\
    &=\; \mJ_v(\vz_t)\, \vdelta \;+\; \mathcal{O}(\|\vdelta\|^2),
\end{aligned}
\end{align}
where $\mJ_v(\vz_t) \triangleq \partial_{\vz} u_\theta(\vz, t, 0)\big|_{\vz = \vz_t}$, proving Eqn.~\eqref{eq:taylor}.\\

\noindent{}For $t \ne r$, the indicator in Eqn.~\eqref{eq:ho} satisfies $\mathbf{1}_{(t \ne r)} = 1$. For the squared distance, $D$ is the mean squared error, with $\mathrm{sg}[v_\theta(\vz_t, t)] - v_\theta(\hat{\vz}_t, t) = -\bm{g}$, the objective becomes
\begin{align}
    \mathcal{L}_{\text{HO}} \;=\; \frac{1}{d}\, \|\bm{g}\|^2.
\end{align}
Substituting the disagreement vector $\bm{e} = u_{\text{bwd}} - \vv^\star$ into the expansion \eqref{eq:app_orders} then yields
\begin{align}
\begin{aligned}
    \mathcal{L}_{\text{HO}} \;&=\; \tfrac{h^2}{d}\, \big\| \mJ_v(\vz_t)\, \big(u_{\text{bwd}} - \vv^\star\big) \big\|^2 \\
    &\quad +\; \mathcal{O}\big(h^3\, \|u_{\text{bwd}} - \vv^\star\|^3\big),
\end{aligned}
\end{align}
which completes the proof of Eqn.~\eqref{eq:ho_linearised}.


\subsection{Proof of Proposition 2 and Proposition 3}
\label{app:proof_sc}
Similarly, we derive the first-order form for the self-consistent higher-order objective stated in Proposition~\ref{prop:ho_self}. In the self-consistent formulation described in Section~\ref{sec:method}, the backward reconstruction begins at the model-predicted clean endpoint $\hat{\vz}_r = \vz_t - h\, u_{\text{fwd}}$, giving $\hat{\vz}_t = \hat{\vz}_r + h\, \hat{u}_{\text{bwd}}$ with $\hat{u}_{\text{bwd}} = u_\theta(\hat{\vz}_r, r, -h)$. From Appendix~\ref{app:proof_roundtrip}, the round-trip displacement is
\begin{align}
	\vdelta = \hat{\vz}_t - \vz_t = h\, (\hat{u}_{\text{bwd}} - u_{\text{fwd}}).
\end{align}
This identity, derived in Appendix~\ref{app:proof_roundtrip}, proves Proposition~2.

Defining the self-consistent disagreement vector $\bm{e} \triangleq \hat{u}_{\text{bwd}} - u_{\text{fwd}}$, we have $\vdelta = h\, \bm{e}$ and substituting into the \eqref{eq:app_orders} gives
\begin{align}
\begin{aligned}
    \mathcal{L}_{\text{HO-SC}} \;&=\; \tfrac{h^2}{d}\, \big\| \mJ_v(\vz_t)\, \big(\hat{u}_{\text{bwd}} - u_{\text{fwd}}\big) \big\|^2 \\
    &\quad +\; \mathcal{O}\big(h^3\, \|\hat{u}_{\text{bwd}} - u_{\text{fwd}}\|^3\big),
\end{aligned}
\end{align}
which establishes Eqn.~\eqref{eq:hosc_linearised}. From Eqn.~\eqref{eq:ho_linearised} and Eqn.~\eqref{eq:hosc_linearised}, it may be observed that both the first order terms of the teacher-forced and self-consistent higher-order objectives share the same quadratic envelope $h^2 / d$ and exclusively differ in the disagreement vector $\bm{e}$. 

\paragraph{Null-space errors.} In both objectives, it may be observed that the higher order term does not penalize the components of $\bm{e}$ in the null space of $\mJ_v(\vz_t)$ at first order. This error $\bm{e}$ in the null space can potentially displace the state by about $h\, \bm{e}$, and since the model's velocity field does not respond to displacements along these directions, the error may compound over successive steps. However, other consistency terms, such as the BiFM term in JBiFM and FJBiFM, and the SC-BiFM term in JSC-BiFM, penalize discrepancies in every coordinate with the same weight, which helps to mitigate this limitation. Additionally, since the MeanFlow \cite{meanflow} term supervises the forward velocity $u_{\text{fwd}}$ directly, it indirectly supervises the backward velocity $u_{\text{bwd}}$ through the BiFM term, which helps to reduce the null-space error. It should also be noted that during training of JSC-BiFM, our implementation detaches $u_{\text{fwd}}$, but $\hat{u}_{\text{bwd}}$ and the field at $\hat{\vz}_t$ are still trained through the residual, so the residual can also be reduced along such directions. We hypothesize that this may be one reason why JSC-BiFM underperforms compared to JBiFM.

\paragraph{The HO term is not redundant with MeanFlow or BiFM.} Our method \ourmethod{} is built on top of the MeanFlow \cite{meanflow} and BiFM \cite{bifm} objectives and is not redundant with either. $\mathcal{L}_{\text{MF}}$ samples only non-negative intervals $h \ge 0$, so it never trains the network on the backward query $u_{\text{bwd}} = u_\theta(\vz_r, r, -h)$. $\mathcal{L}_{\text{BiFM}}$ pulls $u_{\text{bwd}}$ toward the detached $u_{\text{fwd}}$, which $\mathcal{L}_{\text{MF}}$ pulls toward the MeanFlow target, so the two objectives tie $u_{\text{bwd}}$ to the data only indirectly. Moreover, $\mathcal{L}_{\text{MF}}$ and $\mathcal{L}_{\text{BiFM}}$ query the model only at interpolant states, whereas the higher order term also trains the velocity field at $\hat{\vz}_t$, the state reached by the model's own backward step, which inversion visits but standard training does not. It therefore targets the exposure bias described in Appendix \ref{app:proof_identity} and encourages the local flow at the reached state to agree with that at the ground-truth state $\vz_t$, which complements both objectives.


\subsection{Pseudo-Huber Distance}
\label{app:robust}
All bidirectional and higher order terms employ a per-coordinate version of the Pseudo-Huber distance of \cite{ict}, averaged over the $d$ latent dimensions,
\begin{align}
    D(\vdelta) \;=\; \frac{1}{d} \sum_{i=1}^{d} \big(\delta_i^2 + \varepsilon\big)^{1/2},
    \label{eq:robust_norm}
\end{align}
with $\varepsilon = 10^{-5}$ in every experiment. Propositions~\ref{prop:ho_teacher} and~\ref{prop:ho_self} are stated for the squared distance $\frac{1}{d}\|\vdelta\|^2$.
\section{Hyperparameters and Training Details}
\label{app:training}
Table \ref{tab:hyperparameters} summarizes the training configuration for the 2D toy experiments, ImageNet $256{\times}256$ experiments, and SD3 distillation. The 2D toy experiments employ a simple MLP architecture with a width of 512 and are trained on sampled targets. The ImageNet experiments use SiT-B/2, L/2, and XL/2 architectures and are trained on the ImageNet training set for around 400k iterations with a batch size of 256 i.e., 80 epochs. The text-to-image generation experiments utilize LoRA \cite{lora} of rank 256 and $\alpha = 256$ to adapt the state-of-the-art SD3-Medium \cite{sd3} into a few-step image generation model. The training employs the Recap-DataComp-1B \cite{recapdatacomp} dataset with 1M images for 32,000 iterations with a batch size of 32 per step.

\begin{wraptable}[18]{r}{0.48\textwidth}
	\centering
	\small
	\caption{ImageNet $256\times256$ FID of SiT models trained for 80 epochs without guidance with 50 sampling steps. $^{\dagger}$ represents the results reported in the BiFM paper \cite{bifm}.}
	\label{tab:bifm_repro}
	\setlength{\tabcolsep}{6pt}
	\begin{tabular}{lcc}
		\toprule
		Model & Epochs & FID$\downarrow$ \\
		\midrule
		SiT-B/2$^{\dagger}$                  & 80 & 33.0 \\
		SiT-B/2 + BiFM$^{\dagger}$           & 80 & 27.8 \\
		SiT-B/2 + BiFM (Our Reimpl.)         & 80 & 29.88 \\
		SiT-B/2 + JBiFM (Ours)               & 80 & 31.10 \\
		\midrule
		SiT-L/2$^{\dagger}$                  & 80 & 18.8 \\
		SiT-L/2 + BiFM$^{\dagger}$           & 80 & 16.4 \\
		SiT-L/2 + BiFM (Our Reimpl.)         & 80 & 16.94 \\
		SiT-L/2 + JBiFM (Ours)               & 80 & 16.53 \\
		\midrule
		SiT-XL/2$^{\dagger}$                 & 80 & 17.2 \\
		SiT-XL/2 + BiFM$^{\dagger}$          & 80 & 15.5 \\
		SiT-XL/2 + BiFM (Our Reimpl.)        & 80 & 14.93 \\
		SiT-XL/2 + JBiFM (Ours)              & 80 & 14.67 \\
		\bottomrule
	\end{tabular}
\end{wraptable}
\begin{table*}[tp]
	\caption{Training configuration. ImageNet follows the MeanFlow recipe except for the 80-epoch budget and no guidance. The SD3 column is the recipe of the final students.}
	\label{tab:hyperparameters}
	\centering
	\renewcommand{\arraystretch}{1.15}
	\resizebox{0.9\textwidth}{!}{
	\setlength{\tabcolsep}{10pt}
	\begin{tabular}{lccc}
		\toprule
		& 2D Targets & ImageNet $256\times256$ & SD3 Distillation, $512\times512$ \\
		\midrule
		Network & MLP, width 512 & SiT-B/2, L/2, XL/2 & SD3-Medium, LoRA Rank 256, $\alpha = 256$\\
		Conditioning & Null or Class & Class & SD3 Text Encoders, Guidance $w$ \\
		Training data & Sampled targets & ImageNet train & Recap-DataComp-1B, 1M images \\
		Iterations & 20K & 400K (80 epochs) & 32,000 \\
		Batch size & 4096 & 256 & 32 \\
		Optimiser & Adam & Adam & Adam \\
		Learning rate & $10^{-3}$ & $10^{-4}$ & $5 \times 10^{-6}$, linear to 0 after 29.5K \\
		$(\beta_1, \beta_2)$ & $(0.9, 0.999)$ & $(0.9, 0.95)$ & $(0.9, 0.95)$ \\
		Weight Decay & 0 & 0 & 0 \\
		Gradient Clipping & -- & 1.0 & 1.0 \\
		EMA Decay & none & 0.9999 & 0.999 \\
		Mixed Precision & -- & bf16 & bf16 \\
		Condition Dropout & 0 & 0 & 0.1 \\
		\midrule
		Path & linear & linear & linear \\
		Time Sampler & uniform & logit-normal $(-0.4, 1.0)$ & logit-normal $(-2, 2)$, Shift 3 \\
		Fraction with $r \ne t$ & 0.75 & 0.25 & 0.75 \\
		MeanFlow Weighting & uniform, mean & adaptive, $p = 1$ & adaptive, $p = 0.75$ (Generation) or $p = 1$ (Editing) \\
		Robust Distance $\varepsilon$ ($D$ in BiFM and HO terms) & $10^{-5}$ & $10^{-5}$ & $10^{-5}$ \\
		Loss weights $w_{\text{b}}, w_{\text{h}}$ & 1 & 1 & 1 \\
		Warm-up $\lambda(k)$ & Linear till 1K & Linear till 10K & Linear till 2.5K \\
		Teacher & -- & -- & SD3-Medium, Unguided Conditional \\
		Guidance & -- & -- & As in MeanFlow \cite{meanflow}, $\kappa = 0.5$, $w' \sim \mathcal{U}[1, 4]$ \\
		\bottomrule
	\end{tabular}}
\end{table*}

The LoRA \cite{lora} covers the image-stream attention projections, the MLPs, and the adaptive-norm, embedding and output projections of the MMDiT, following Flash-SD3 \cite{flashdiffusion}. We do not adapt any of the text-stream attention projections, which are frozen to the pre-trained SD3-Medium weights. We adapt the MMDiT architecture to embed the interval and guidance embeddings, which are trained in full. The output layers of these embeddings are initialized from zero, so that the model starts from the pre-trained SD3-Medium weights and learns to adapt to few-step generation. We employ SD3's time shift of 3 for the training and inference of the few-step students. We employ an Euler sampler from $t = 1$ to $t = 0$ for sample images for both class-conditional ImageNet and text-to-image experiments. The models query the network with the current timestep $t_{\text{cur}}$ and the interval $h = t_{\text{cur}} - t_{\text{next}}$ of each step.

Since BiFM \cite{bifm} has not publicly released code, we re-implement it based on the details provided in its paper. We add the BiFM consistency term of Eqn.~\eqref{eq:bifm} to our MeanFlow implementation with the settings in Table \ref{tab:hyperparameters}, and train every model with the same budget. Table~\ref{tab:bifm_repro} compares our reimplementation with the results reported by BiFM at 50 NFEs. Our reimplementation reaches FIDs within 2.1 points of the reported BiFM results for SiT-B/2 and about 0.6 points for SiT-L/2 and a lower FID for SiT-XL/2. \ourmethod{} further lowers the FID of our BiFM at SiT-L/2 and SiT-XL/2, while at SiT-B/2 it is higher.

\section{RF-Inversion with Average Velocities}
We conduct few-step text-to-image editing experiments using the RF-Inversion \cite{rfinversion}. Since RF-Inversion is designed for flow-matching models that predict the instantaneous velocity, we slightly adapt it to our setting of models that predict the average velocity over the interval $h$. Specifically, we replace the instantaneous velocity $u_\theta(\vz, t)$ in RF-Inversion with the average velocity $u_\theta(\vz, t, h)$ of our models over the interval $h$. This allows us to apply RF-Inversion to our few-step distilled models while preserving the benefits of the original method. We redefine the inversion and editing steps as follows, where $\gamma$ and $\eta$ are the inversion and editing guidance scales, respectively, and $\tau$ is the fraction of steps to apply editing guidance.

Let $1 = \sigma_0 > \sigma_1 > \dots > \sigma_N = 0$ be the generation grid with steps $\Delta_i = \sigma_i - \sigma_{i+1}$, let $\vx$ be the latent of the source image and $\vepsilon \sim \mathcal{N}(\mathbf{0}, \mI)$. The inversion process starts from the latent of the source image and takes one backward step under the empty prompt $\varnothing$,
\begin{align}
    u_i &= u_\theta(\vz_{\sigma_{i+1}}, \sigma_{i+1}, -\Delta_i \mid \varnothing), \nonumber \\
    \hat{u}_i &= u_i + \gamma \Big( \frac{\vepsilon - \vz_{\sigma_{i+1}}}{1 - \sigma_{i+1}} - u_i \Big), \nonumber \\
    \vz_{\sigma_i} &= \vz_{\sigma_{i+1}} + \Delta_i\, \hat{u}_i.
    \label{eq:rf_invert}
\end{align}
During editing, the process starts from the inverted $\vz_{\sigma_0}$ and, for $i = 0, \dots, N-1$, takes one forward step under the edit prompt $c$,
\begin{align}
    v_i &= -\,u_\theta(\vz_{\sigma_i}, \sigma_i, \Delta_i \mid c), \nonumber \\
    \hat{v}_i &= v_i + \eta_i \Big( \frac{\vx - \vz_{\sigma_i}}{\sigma_i} - v_i \Big), \nonumber \\
    \vz_{\sigma_{i+1}} &= \vz_{\sigma_i} + \Delta_i\, \hat{v}_i,
    \label{eq:rf_edit}
\end{align}
with $\eta_i = \eta$ for $i < \lfloor \tau N \rfloor$ and $\eta_i = 0$ otherwise. With $\gamma = \eta = 0$, \eqref{eq:rf_invert} is the backward step of Eqn.~\eqref{eq:reconstruction} and \eqref{eq:rf_edit} is the MeanFlow step $\vz_r = \vz_t - h\, u_\theta(\vz_t, t, h)$, respectively. For SD3-Medium, $u_\theta$ is replaced by its instantaneous velocity, and classifier-free guidance is used only in the editing pass.

As RF-Inversion does not provide a setting for few-step editing, we employ a common setting on PIE-Bench for every model. We set $\gamma = 0$, so that the inversion follows each model's own backward steps without the controller pulling it toward the noise, and the reconstruction reflects the inversion of each objective. During editing we employ $\eta = 0.5$ on the first quarter of the steps ($\tau = 0.25$), which preserves the layout of the source image while the remaining steps apply the edit. The inversion utilizes the empty prompt, and the students invert at guidance $w = 1$ and edit at $w = 4$. 

For stroke-to-image generation, we follow the LSUN protocol of RF-Inversion \cite{rfinversion} with $\gamma = 0.5$ and $\eta = 0.9$. Here $\tau$ is a step index rather than a fraction. The inversion runs only to $\sigma_s$, generation starts at step $s$, and $\eta$ is applied up to step $\tau$. SD3-Medium employs $(s, \tau) = (3, 5)$ at 28 steps as in \cite{rfinversion}, and the students employ $(s, \tau) = (2, 3)$, $(1, 2)$ and $(0, 1)$ at 16, 8 and 4 steps, which start and stop the guidance at similar noise levels.

\section{Additional Results}
\subsection{PIE-Bench with Editing Guidance $\eta = 0.7$}

\begin{table}[!ht]
	\begin{minipage}[t]{0.48\linewidth}
			\caption{PIE-Bench \cite{pnpinversion} evaluation with the RF-Inversion editing guidance $\eta = 0.7$ instead of $\eta = 0.5$. All other settings are as in Table~\ref{tab:piebench}. At each NFE, the best value is in bold and the second best is underlined, decided on unrounded values.}
	\label{tab:piebench_eta07}
	\centering
	\footnotesize
	\renewcommand{\arraystretch}{1.15}
	\setlength{\tabcolsep}{3pt}
	\fitlinewidth{
	\begin{tabular}{lccccc}
		\toprule
		Model & NFE & LPIPS $\downarrow$ & PSNR $\uparrow$ & SSIM $\uparrow$ & CLIP $\uparrow$ \\
		\midrule
		SD3-Medium & 28 & 0.161 & 19.15 & 0.780 & 24.02 \\
		\midrule
		SD3-Medium & 16 & 0.167 & 19.40 & 0.776 & \textbf{23.81} \\
		MeanFlow & 16 & 0.141 & \underline{20.17} & 0.800 & \underline{22.70} \\
		BiFM & 16 & \underline{0.134} & 20.03 & \underline{0.803} & 22.61 \\
		\ourmethod{} & 16 & \textbf{0.124} & \textbf{20.54} & \textbf{0.815} & 22.50 \\
		\midrule
		SD3-Medium & 8 & 0.188 & 19.45 & 0.755 & \textbf{23.26} \\
		MeanFlow & 8 & 0.157 & 20.02 & 0.778 & \underline{22.40} \\
		BiFM & 8 & \underline{0.133} & \underline{20.30} & \underline{0.802} & 22.20 \\
		\ourmethod{} & 8 & \textbf{0.125} & \textbf{20.88} & \textbf{0.810} & 22.18 \\
		\midrule
		SD3-Medium & 4 & 0.230 & 18.43 & 0.719 & \textbf{21.94} \\
		MeanFlow & 4 & 0.205 & 19.50 & 0.738 & 21.36 \\
		BiFM & 4 & \textbf{0.161} & \underline{20.18} & \textbf{0.770} & \underline{21.58} \\
		\ourmethod{} & 4 & \underline{0.165} & \textbf{20.60} & \underline{0.762} & 21.43 \\
	\bottomrule
	\end{tabular}}

	\end{minipage}\hfill
	\begin{minipage}[t]{0.48\linewidth}
			\caption{Stroke-to-image with RF-Inversion~\cite{rfinversion} on 300 LSUN bedroom and 300 church strokes. L2 to the stroke measures faithfulness and KID ($\times 10^3$, standard deviation 3 to 6) measures realism, both lower is better. The students use $p = 1$ at $512{\times}512$, and SD3-Medium also runs at $512{\times}512$ with CFG 4. At each NFE, the best student is in bold and the second best is underlined.}
	\label{tab:stroke}
	\centering
	\footnotesize
	\renewcommand{\arraystretch}{1.15}
	\setlength{\tabcolsep}{3pt}
	\fitlinewidth{
	\begin{tabular}{lccccc}
		\toprule
		& & \multicolumn{2}{c}{L2 $\downarrow$} & \multicolumn{2}{c}{KID $\downarrow$} \\
		\cmidrule(lr){3-4} \cmidrule(lr){5-6}
		Model & NFE & Bedroom & Church & Bedroom & Church \\
		\midrule
		SD3-Medium & 28 & 63.0 & 63.0 & 34.4 & 71.0 \\
		\midrule
		MeanFlow & 16 & 58.3 & 56.6 & 42.6 & \underline{60.0} \\
		BiFM & 16 & \underline{57.4} & \underline{56.5} & \underline{41.3} & 62.6 \\
		\ourmethod{} & 16 & \textbf{55.9} & \textbf{55.2} & \textbf{38.7} & \textbf{58.2} \\
		\midrule
		MeanFlow & 8 & 46.8 & 44.9 & \underline{43.9} & \textbf{65.7} \\
		BiFM & 8 & \underline{45.2} & \underline{44.0} & 45.7 & 69.7 \\
		\ourmethod{} & 8 & \textbf{44.4} & \textbf{43.2} & \textbf{40.0} & \underline{66.9} \\
		\midrule
		MeanFlow & 4 & 49.0 & 47.4 & \underline{46.3} & \textbf{69.9} \\
		BiFM & 4 & \underline{47.6} & \underline{46.4} & 49.1 & 73.9 \\
		\ourmethod{} & 4 & \textbf{46.6} & \textbf{45.8} & \textbf{43.6} & \underline{70.8} \\
		\bottomrule
	\end{tabular}}

	\end{minipage}
\end{table}

Table \ref{tab:piebench_eta07} shows the PIE-Bench evaluation with a stronger editing guidance $\eta = 0.7$. A larger $\eta$ pulls the edit closer to the source image, which improves the preservation of the unedited region for every model. This is reflected in the improved PSNR and SSIM of every model at every step count compared to results with $\eta = 0.5$ in Table~\ref{tab:piebench}. At 16 and 8 NFEs, \ourmethod{} achieves the best LPIPS, PSNR and SSIM among the few-step models, as with $\eta = 0.5$. At 4 NFEs, \ourmethod{} achieves the best PSNR, while BiFM achieves the best LPIPS and SSIM. Compared with the CLIP score of 20.21 for the unedited source images with the target prompts, the few-step models achieve CLIP scores 1.15 to 3.04 points higher at $\eta = 0.5$ and $0.7$. A larger $\eta$ improves the LPIPS and lowers the CLIP score of every few-step model.

\subsection{Sweep of the Editing Guidance}
\begin{table}[!ht]
	\caption{PIE-Bench LPIPS of the unedited region and CLIP score of the edit for BiFM and \ourmethod{}, trained with $p = 1$, across the RF-Inversion editing guidance $\eta$. All other settings are as in Table~\ref{tab:piebench}. A larger $\eta$ keeps more of the source image.}
	\label{tab:piebench_eta_sweep}
	\centering
	\small
	\setlength{\tabcolsep}{4pt}
	\begin{tabular}{lcccccccc}
		\toprule
		& \multicolumn{4}{c}{NFE 8} & \multicolumn{4}{c}{NFE 16} \\
		\cmidrule(lr){2-5} \cmidrule(lr){6-9}
		& \multicolumn{2}{c}{BiFM} & \multicolumn{2}{c}{\ourmethod{}} & \multicolumn{2}{c}{BiFM} & \multicolumn{2}{c}{\ourmethod{}} \\
		\cmidrule(lr){2-3} \cmidrule(lr){4-5} \cmidrule(lr){6-7} \cmidrule(lr){8-9}
		$\eta$ & LPIPS $\downarrow$ & CLIP $\uparrow$ & LPIPS $\downarrow$ & CLIP $\uparrow$ & LPIPS $\downarrow$ & CLIP $\uparrow$ & LPIPS $\downarrow$ & CLIP $\uparrow$ \\
		\midrule
		0.3 & 0.256 & 23.08 & 0.218 & 23.01 & 0.242 & 23.55 & 0.204 & 23.55 \\
		0.4 & 0.210 & 22.93 & 0.179 & 22.78 & 0.199 & 23.51 & 0.173 & 23.36 \\
		0.5 & 0.170 & 22.70 & 0.150 & 22.54 & 0.167 & 23.25 & 0.149 & 23.07 \\
		0.6 & 0.145 & 22.41 & 0.133 & 22.34 & 0.146 & 22.94 & 0.133 & 22.81 \\
		0.7 & 0.133 & 22.20 & 0.125 & 22.18 & 0.134 & 22.61 & 0.124 & 22.50 \\
		0.8 & 0.128 & 21.98 & 0.120 & 21.89 & 0.129 & 22.37 & 0.120 & 22.29 \\
		\bottomrule
	\end{tabular}
\end{table}

Table \ref{tab:piebench_eta_sweep} reports the LPIPS and CLIP scores of BiFM and \ourmethod{} for editing guidance $\eta$ from 0.3 to 0.8. A larger $\eta$ lowers both the LPIPS and the CLIP score of both models. At several settings, \ourmethod{} achieves both a lower LPIPS and a higher CLIP score than BiFM with a stronger guidance. For example, at 16 NFEs, \ourmethod{} with $\eta = 0.6$ reaches 0.133 LPIPS and 22.81 CLIP, while BiFM with $\eta = 0.7$ reaches 0.134 LPIPS and 22.61 CLIP. Hence, the lower CLIP score of \ourmethod{} at a fixed $\eta$ reflects its stronger preservation of the unedited region rather than weaker editing.

\subsection{Stroke-to-Image Generation}

We conduct stroke-to-image generation experiments using the few-step distilled models employing RF-Inversion \cite{rfinversion}. Table \ref{tab:stroke} shows the performance comparison of the few-step distilled models on the stroke-to-image generation using models trained with adaptive weighting $p = 1.0$ for 32K steps. We infer using a guidance value of 4 for the few-step models and for SD3-Medium \cite{sd3}, which also runs at $512{\times}512$. It may be observed that our method has the best L2 on both bedroom and church strokes at every step count, and the best bedroom KID. The results indicate that our method is the most faithful to the strokes among the few-step distilled models, with realism comparable to or better than other methods.

\begin{figure*}[!ht]
	\centering
	\includegraphics[width=0.9\linewidth]{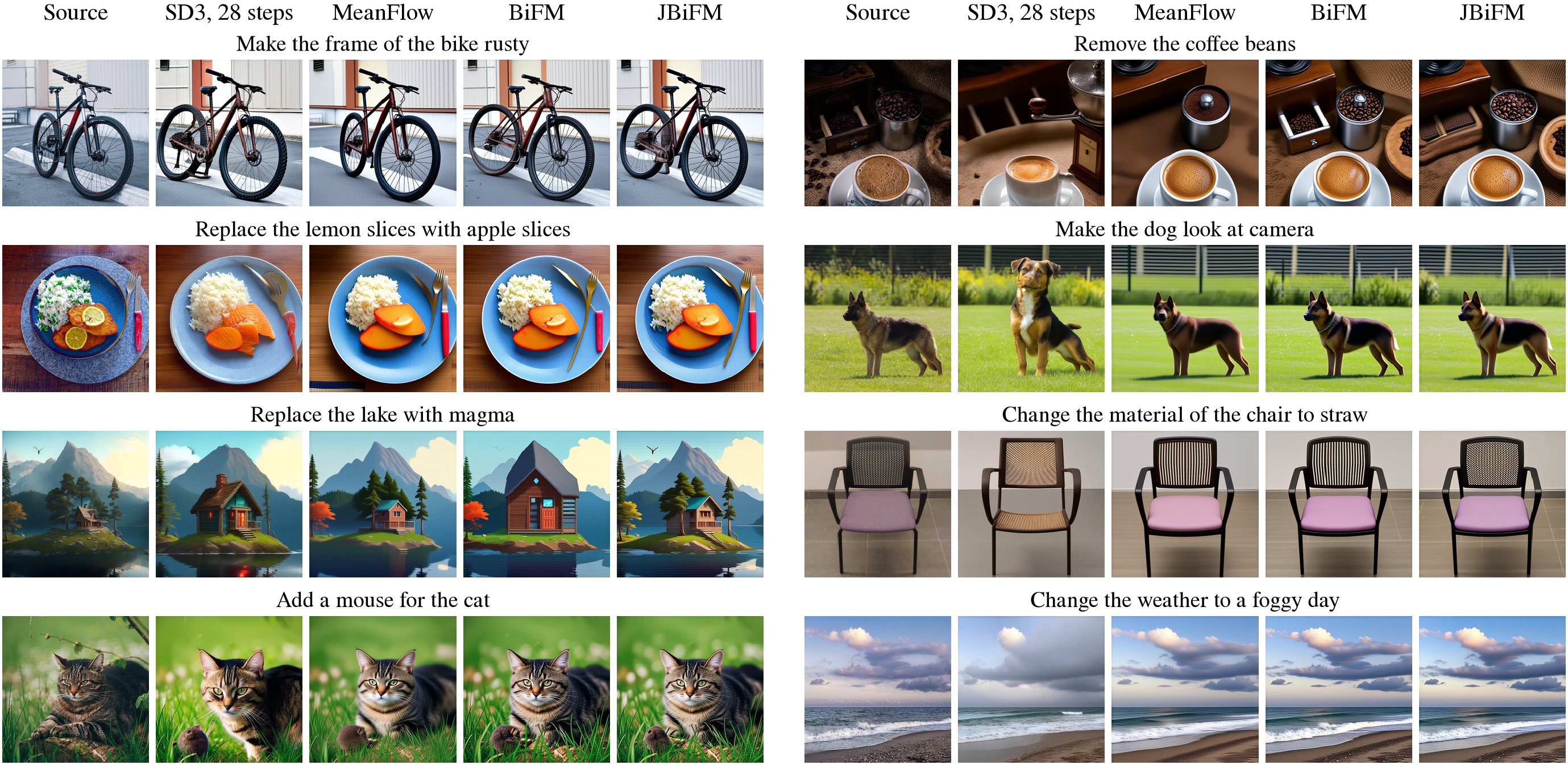}
	\caption{Additional PIE-Bench edits with RF-Inversion. The students use adaptive weighting $p = 1$, guidance 4 and 8 steps, and SD3-Medium uses classifier-free guidance of 4 and 28 steps.}
	\label{fig:piebench_more}
\end{figure*}

\begin{figure*}[!ht]
	\centering
	\includegraphics[width=0.9\linewidth]{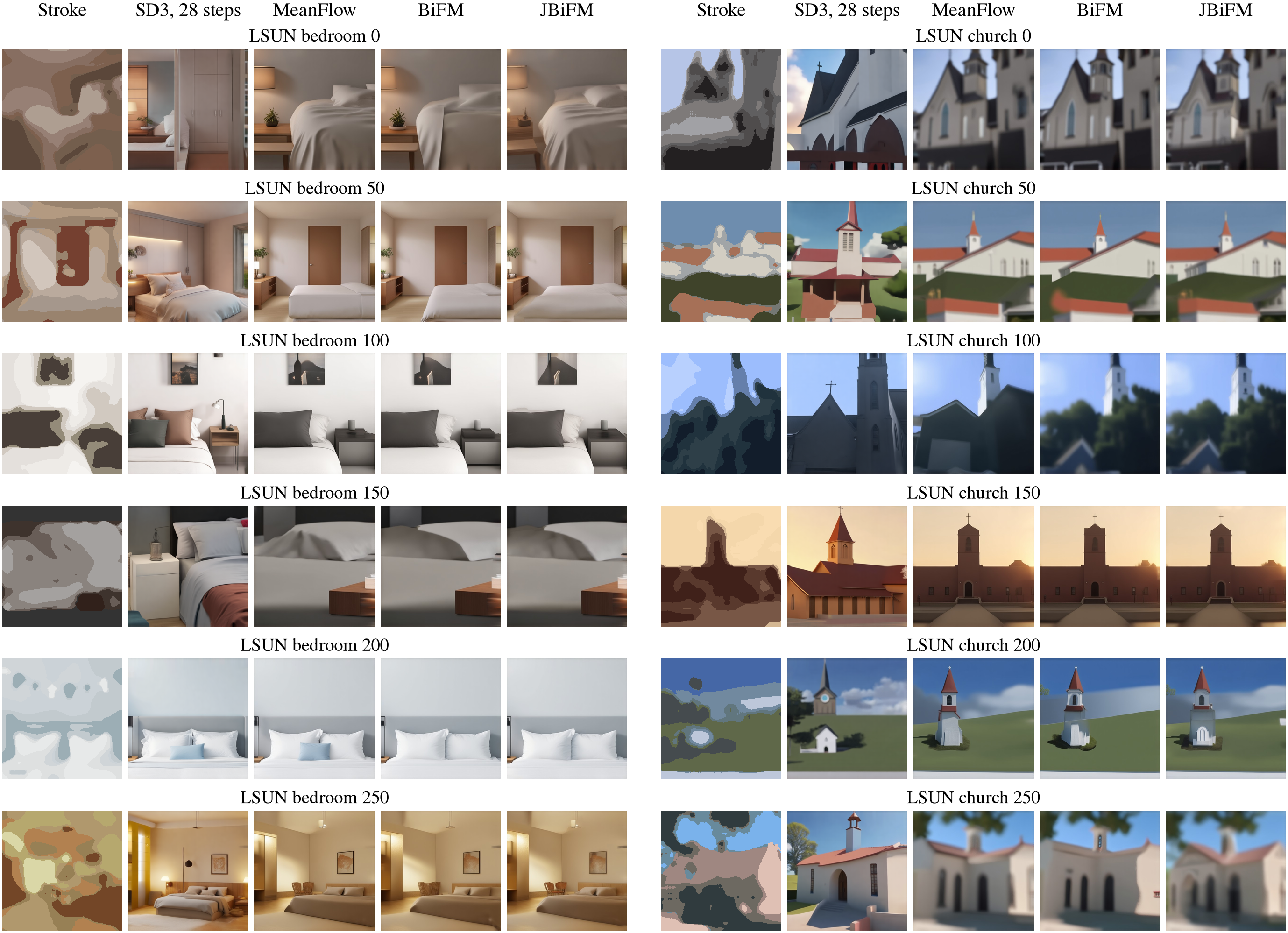}
	\caption{Additional stroke-to-image results with RF-Inversion on LSUN bedroom and church strokes. The students use adaptive weighting $p = 1$, guidance 4 and 8 steps, and SD3-Medium uses classifier-free guidance of 4 and 28 steps, all at $512{\times}512$.}
	\label{fig:stroke_more}
\end{figure*}

\subsection{Additional Samples}
\label{app:samples}
Figure \ref{fig:piebench_more} shows additional PIE-Bench edits and Figure~\ref{fig:stroke_more} shows additional stroke-to-image results.

\section{Impact of Adaptive Weighting}
We conduct an ablation study to evaluate the impact of adaptive weighting on the performance of our few-step distilled models. Unlike ImageNet \cite{imagenet}, where each model is trained from scratch for 400K iterations, adapting SD3 \cite{sd3} models to few-step generation comes with a challenge. Particularly, given the billion parameter scale of SD3, end-to-end fine-tuning requires significant computational resources and time. Additionally, given SD3 is a state-of-the-art text-to-image model that achieves high-quality image generation at high NFEs, adapting it to few-step generation in a few iterations with a small number of parameters such as LoRA \cite{lora} is a challenging task.

We leverage the adaptive weighting of the MeanFlow loss \cite{meanflow,geng2025ect} to address this challenge. Only $\mathcal{L}_{\text{MF}}$ is weighted, by $1/\mathrm{sg}(e + 10^{-3})^p$, where $e$ is the per-sample squared error summed over the latent elements. At adaptive weighting $p = 1.0$, this scales each per-sample MeanFlow loss to about 1.0, while lower adaptive weighting values penalize higher losses. Lower adaptive weighting values therefore result in large loss values and high gradient norms.

\begin{table}[!ht]
	\begin{minipage}[t]{0.44\linewidth}
		\caption{COCO-5K FID of the students for each adaptive weighting $p$ with guidance values of 4.0. All nine were trained for 32,000 steps. For each $p$ and NFE, the best objective is in bold.}
		\label{tab:sd3_p}
		\centering
		\footnotesize
		\renewcommand{\arraystretch}{1.15}
		\setlength{\tabcolsep}{3pt}
		\fitlinewidth{
		\begin{tabular}{llccccc}
			\toprule
			$p$ & Objective & NFE 1 & 2 & 4 & 8 & 50 \\
			\midrule
			\multirow{3}{*}{1.0} & MeanFlow & 159.55 & 55.38 & 28.68 & 26.58 & 28.53 \\
			& BiFM & \textbf{155.90} & 53.14 & 26.80 & 25.86 & 28.84 \\
			& \ourmethod{} & 175.69 & \textbf{51.65} & \textbf{26.27} & \textbf{25.12} & \textbf{28.31} \\
			\midrule
			\multirow{3}{*}{0.75} & MeanFlow & 62.34 & 32.80 & 27.61 & 26.86 & 28.93 \\
			& BiFM & 57.02 & 33.00 & 26.34 & 27.01 & 29.14 \\
			& \ourmethod{} & \textbf{49.50} & \textbf{28.32} & \textbf{25.39} & \textbf{26.68} & \textbf{28.69} \\
			\midrule
			\multirow{3}{*}{0.5} & MeanFlow & \textbf{46.29} & \textbf{25.15} & 28.88 & \textbf{28.48} & \textbf{29.03} \\
			& BiFM & 53.84 & 31.87 & 30.10 & 29.42 & 29.38 \\
			& \ourmethod{} & 57.03 & 28.94 & \textbf{26.93} & 28.69 & 29.48 \\
			\bottomrule
		\end{tabular}}
	\end{minipage}\hfill
	\begin{minipage}[t]{0.5\linewidth}
		\caption{PIE-Bench editing of the students trained with adaptive weighting $p = 1$ and $p = 0.75$, with RF-Inversion as in Table~\ref{tab:piebench}. For each $p$ and NFE, the best value is in bold and the second best is underlined.}
		\label{tab:piebench_p}
		\centering
		\footnotesize
		\renewcommand{\arraystretch}{1.15}
		\setlength{\tabcolsep}{3pt}
		\fitlinewidth{
		\begin{tabular}{llcccccc}
			\toprule
			$p$ & Model & NFE & LPIPS $\downarrow$ & PSNR $\uparrow$ & SSIM $\uparrow$ & CLIP $\uparrow$ \\
			\midrule
			\multirow{6}{*}{1.0} & MeanFlow & 8 & 0.211 & 18.46 & 0.732 & \textbf{22.72} \\
			& BiFM & 8 & \underline{0.170} & \underline{19.04} & \underline{0.771} & \underline{22.70} \\
			& \ourmethod{} & 8 & \textbf{0.150} & \textbf{19.67} & \textbf{0.783} & 22.54 \\
			\cmidrule(lr){2-7}
			& MeanFlow & 4 & 0.276 & 17.83 & 0.692 & 21.38 \\
			& BiFM & 4 & \underline{0.233} & \underline{18.67} & \textbf{0.720} & \textbf{21.88} \\
			& \ourmethod{} & 4 & \textbf{0.225} & \textbf{19.01} & \underline{0.720} & \underline{21.63} \\
			\midrule
			\multirow{6}{*}{0.75} & MeanFlow & 8 & 0.214 & \textbf{18.52} & 0.729 & 22.50 \\
			& BiFM & 8 & \underline{0.201} & 18.47 & \textbf{0.743} & \textbf{22.83} \\
			& \ourmethod{} & 8 & \textbf{0.195} & \underline{18.51} & \underline{0.742} & \underline{22.79} \\
			\cmidrule(lr){2-7}
			& MeanFlow & 4 & 0.274 & \textbf{18.18} & \underline{0.695} & 21.33 \\
			& BiFM & 4 & \underline{0.266} & \underline{18.17} & \textbf{0.695} & \textbf{21.89} \\
			& \ourmethod{} & 4 & \textbf{0.265} & 17.99 & 0.694 & \underline{21.83} \\
			\bottomrule
		\end{tabular}}
	\end{minipage}
\end{table}

\begin{table}[!ht]
	\caption{Ratio of the gradient norm of the consistency terms to that of the MeanFlow term, in percent, for the BiFM and \ourmethod{} students trained with each $p$, at fixed times $t$ with $r = t/2$. Each entry is the median over 100 COCO-5K images, each evaluated as a batch of one, with the MeanFlow loss weighted by the $p$ the student was trained with.}
	\label{tab:sd3_p_ratio}
	\centering
	\small
	\setlength{\tabcolsep}{7.5pt}
	\begin{tabular}{lcccccc}
		\toprule
		& \multicolumn{3}{c}{BiFM} & \multicolumn{3}{c}{\ourmethod{}} \\
		\cmidrule(lr){2-4} \cmidrule(lr){5-7}
		$t$ & $p = 1$ & $p = 0.75$ & $p = 0.5$ & $p = 1$ & $p = 0.75$ & $p = 0.5$ \\
		\midrule
		0.2 & 11 & 1.8 & 0.12 & 22 & 0.81 & 0.063 \\
		0.4 & 6.5 & 0.46 & 0.070 & 5.2 & 0.54 & 0.10 \\
		0.6 & 12 & 0.66 & 0.048 & 45 & 0.40 & 0.076 \\
		0.8 & 5.9 & 0.32 & 0.021 & 70 & 0.97 & 0.022 \\
		1.0 & 238 & 0.87 & 0.0025 & 815 & 3.5 & 0.021 \\
		\bottomrule
	\end{tabular}
\end{table}

Table \ref{tab:sd3_p} shows the performance comparison of the models trained with different adaptive weighting values $p$ for 32K steps. It may be observed that the models trained with lower adaptive weighting values $p = 0.5$ and $p = 0.75$ perform better than the models trained with $p = 1.0$ at 1 and 2 steps, while at 8 and 50 steps $p = 1$ is best for every objective. Additionally, at adaptive weighting $p = 0.5$, BiFM trails MeanFlow at every step count, and JBiFM trails it at every step count except 4. Similarly, Table \ref{tab:piebench_p} compares PIE-Bench editing at $p = 1$ and $p = 0.75$. JBiFM's editing lead over BiFM shrinks at $p = 0.75$, and at 4 steps BiFM has the higher PSNR and SSIM. 

We hypothesize that the high loss values and gradient norms at lower $p$ make it difficult for the model to learn the consistency terms effectively. Table \ref{tab:sd3_p_ratio} shows the ratio of the gradient norm of the consistency terms to that of the MeanFlow term, in percent, for the BiFM and JBiFM students trained with each $p$, at fixed times $t$ with $r = t/2$ on 100 COCO-5K images. At $p = 1$, the gradient of the consistency terms is 5\% to 70\% of that of the MeanFlow term for $t \le 0.8$ and exceeds it at $t = 1$, while at $p = 0.75$ it falls below 4\% and at $p = 0.5$ below 0.2\% at every $t$.
\section{Limitations and Future Work}
\label{sec:limitations_and_future_work}
While we explored the impacts of various higher-order terms through 2D datasets, we did not explore the effects of higher-order terms on image datasets such as ImageNet \cite{imagenet}, except for JBiFM. Additionally, our experiments relied on adapting a state-of-the-art image generation model such as SD3 \cite{sd3} to a few-step model with LoRA \cite{lora} adapters. This leaves a gap in understanding the effects of higher-order terms when a text-to-image model is trained from scratch rather than adapted. Additionally, our text-to-image experiments involve only 32,000 training steps with a batch size of 32. Understanding the effects of higher-order terms on larger datasets with longer training schedules is an important direction for future work. Our higher-order terms are built on the foundations of MeanFlow \cite{meanflow} and BiFM \cite{bifm} and require additional computation during training. Improved formulations such as iMF \cite{imf}, which predict the instantaneous velocity alongside the average velocity, could reduce this computation, as the target velocity of the higher-order term would come from the same forward pass, and are another important direction for future work.

\clearpage
\section*{LLM Usage Statement}
LLMs and other generative AI tools were used in this work. The tools used were LLM-based coding agents (Claude Code and OpenCode, driven by Anthropic Claude and Z.ai GLM models), OpenAI GPT models, and Google Gemini models, accessed via public APIs and internally hosted deployments. They were used for writing and editing text (language, restructuring, drafting prose), related work and citations, code and implementation, experiments (design and execution results), data (dataset creation, annotation), and figures and diagrams. No LLM or generative AI tool was involved in the research ideas, hypotheses, claims, or conclusions. The authors take full responsibility for the content of this paper.

\section*{Acknowledgments}
This research was sponsored by grant number 2019844 from the National Science Foundation AI Institute for Foundations of Machine Learning (IFML). The authors thank the Texas Advanced Computing Center (TACC) at The University of Texas at Austin for providing HPC resources that have contributed to the research results reported in this paper. URL: http://www.tacc.utexas.edu. 

{
    \bibliographystyle{ieeenat_fullname}
    \bibliography{main}
}

\end{document}